\documentclass[preprint,12pt]{elsarticle}

\usepackage{amssymb}
\usepackage{url}
\usepackage{graphicx}%
\usepackage{multirow}%
\usepackage{amsmath,amssymb,amsfonts}%
\usepackage{amsthm}%
\usepackage{mathrsfs}%
\usepackage{xcolor}%
\usepackage{textcomp}%
\usepackage{manyfoot}%
\usepackage{booktabs}%
\usepackage{subcaption}
\usepackage{listings}%
\usepackage{bbm}
\usepackage{suffix}
\usepackage{rotating}
\usepackage{appendix}

\usepackage{tocloft}  
\usepackage{appendix} 
\usepackage{lipsum}   
\usepackage{pifont}

\usepackage{soul}

\soulregister\ref7
\soulregister\pageref7
\soulregister\eqref7
\soulregister\cite7
\soulregister\citet7
\soulregister\citep7

\newcommand{\nocontentsline}[3]{}
\newcommand{\tocless}[2]{\bgroup\let\addcontentsline=\nocontentsline#1{#2}\egroup}

\usepackage{soul,xcolor}

\newtheorem{proposition}{Proposition}

\journal{TBD}

\begin{document}
\begin{frontmatter}

\title{Understanding the Role of Dropout in Deep Echo State Networks}
\author{Mario Mallea} 
\author{Àngela Nebot} 
\author{Francisco Mugica} 
\affiliation{organization={Universitat Politècnica de Catalunya - BarcelonaTech (UPC)},
    addressline={Soft Computing Research Group at the Intelligent Data Science and Artificial Intelligence Research Center},
    city={Barcelona},
  country={Spain}}

\begin{abstract}
Deep Echo State Networks (Deep ESNs) leverage hierarchical representations to capture multiple temporal scales efficiently. However, we show that the sequential application of randomized nonlinear mappings accumulates collinear features, deteriorates the condition number of the readout, and amplifies estimator variance. The standard closed-form solution of Deep ESNs based on ridge regression fails to address these depth-induced correlations. To address this, we formalize the first dropout framework for Deep ESNs. We derive a closed-form readout solution that acts as both a feature preconditioner and an adaptive variance penalty. We explore various dropout strategies, ranging from conventional fixed rates to dynamically calibrated rates based on linear and mutual information redundancy metrics at both intra-layer and inter-layer levels. Extensive evaluations on controlled benchmarks reveal that increasing the dropout rate in deeper layers—acts as a powerful structural bias, dominating generalization improvements under noise. Furthermore, 
real-world energy forecasting experiments confirm the accuracy and computational efficiency of the proposed Deep ESN Dropout framework.
\end{abstract}

\begin{highlights}
    \item Description of redundancy issues in deep echo state networks.
    \item Derivation of a regularized closed-form solution for dropout in deep echo state networks.
    \item Study of dropout application in deep echo state networks.
    \item Empirical demonstration that increasing dropout rates with network depth is a structural bias for generalization.
\end{highlights}


\end{frontmatter}

\section{Introduction}

Deep Echo State Networks (Deep ESNs) \cite{gallicchio2017deep} represent a highly efficient paradigm in recurrent neural networks, successfully deployed across diverse real-world applications \cite{gong2025deep,gao2023dynamic,li2025decomposition,ishaq2022cnn,bouazizi2023enhancing,wang2025sparse}. By stacking randomized recurrent neurons (reservoirs), Deep ESNs extract hierarchical representations that unlock the recognition of multiple temporal scales \cite{gallicchio2017hierarchical}. However, in randomized neural architectures, injecting new non-linear features does not monotonically translate into increased predictive capacity. As we formally establish in this work, architectural depth induces a fundamental mathematical trade-off: while successive layers increase the participation ratio and expand the representational dimensionality, they inevitably amplify collinear features. This redundancy deteriorates the condition number of the final concatenated readout, resulting in unstable estimators, extreme sensitivity to noise, and a variance inflation that neutralizes the advantages of the deep architecture.

Standard Deep ESN training typically relies on Tikhonov regularization (Ridge regression), which imposes a uniform penalty that fails to explicitly target the highly correlated, noise-amplifying features generated by the hierarchical cascade. While current literature acknowledges the redundancy issues in Deep ESNs \cite{wang2025interlayer} and analyzes the empirical richness of hierarchical reservoirs \cite{gallicchio2019richness}, the critical connection between the closed-form learning mechanics and the network's generalization capacity remains unexplored. Therefore, the trade-off between representational flexibility and structural redundancy requires a more rigorous and hierarchical regularization strategy.

To bridge this gap, we formalize the first deterministic dropout framework explicitly derived for Deep ESNs. Dropout \cite{srivastava2014dropout} is a technique to sparsify the neural architecture by randomly deleting neurons along with their connections during training to prevent hard-coded paths that promote overfitting \cite{wang2013fast}. Rather than treating dropout as a stochastic training heuristic, we analytically marginalize the Bernoulli dropout mask to derive an exact, closed-form readout solution. This formulation acts simultaneously as a redundancy-aware preconditioner and an adaptive variance penalty. In our framework, dropout can be defined either with a fixed dropout rate, as usual, or with different retention tendencies to penalize intra-layer or inter-layer redundancy. This redundancy can capture linear or non-linear relationships, and its sensitivity can be calibrated either as a hyperparameter or according to a desired density penalty.

Our framework allows us to systematically investigate the role of Dropout in Deep ESNs through the following research questions:

\begin{itemize}
\item Does dropout act as an effective regularization method for hierarchically connected reservoirs?

\item Can depth-dependent retention tendencies properly condition Deep ESNs and mitigate redundancy issues?

\item Does adaptive redundancy-based dropout improve generalization compared with non-adaptive dropout?

\item How does this dropout framework generalize to real-world applications?

\end{itemize}

Our experiments are divided into two parts: controlled forecasting benchmarks and industrial energy demand forecasting. The former is designed to measure generalization and resilience to noise in three popular dynamical systems. The latter is designed to measure the applicability and competitiveness of our methods against state-of-the-art models in ten challenging real-world scenarios.

The core contributions and key innovations of this study are:

\begin{itemize}
    \item Mathematical characterization of Deep ESN. In Sec.~\ref{sec:ana_of_DESN}, we provide a formal analysis demonstrating that while depth increases the layer-wise participation ratio, it simultaneously degrades the condition number of the final readout, necessitating feature-specific regularization.
    
    \item Deterministic closed-form Deep ESN Dropout. In Sec.~\ref{sec:drop_as_reg}, we derive an analytical solution for applying dropout in Deep ESNs, moving beyond Monte Carlo approximations to yield a one-shot readout that penalizes feature variance.
    
    \item Adaptive redundancy-aware retention rules. In Sec.~\ref{sec:proposals}, we introduce a hyperbolic retention mapping that dynamically adjusts dropout rates based on linear and non-linear (Mutual Information) redundancy scores, automatically tuning sensitivity to achieve desired sparsity densities. 
    
    \item Empirical evidence of structural bias for generalization. In Sec.~\ref{sec:controlled_exp}, we present extensive evaluations on controlled chaotic benchmarks. In Sec.~\ref{sec:controlled_results}, we demonstrate that optimal dropout rates should not be uniform. We determine that the dropout rate should increase with network depth and that this strategy dominates improvements in generalization under noise.
    
    \item Real-world validation and scalability. In Sec.~\ref{sec:industrial_exp}, we present ten non-stationary industrial energy demand forecasting tasks. In Sec.~\ref{sec:industrial_results}, we show that our Deep ESN Dropout outperforms existing reservoir variants while maintaining the computational efficiency of reservoir computing. The best results were achieved efficiently by considering a dropout rate based on non-linear redundancy and calibrating the sensitivity through a validated density.
\end{itemize}

\section{Related Work}

\subsection{Deep Echo State Networks}

Deep ESNs combine the hierarchical feature-extraction capabilities of deep learning with the training efficiency of reservoir computing \cite{gallicchio2017deep, gallicchio2017hierarchical}. This architecture has been widely adopted across diverse domains, including fault diagnosis \cite{gong2025deep}, wave height forecasting \cite{gao2023dynamic}, wind speed prediction \cite{li2025decomposition}, solar energy forecasting \cite{ishaq2022cnn}, EEG-based emotion recognition \cite{bouazizi2023enhancing,khan2023aad}, and chaotic time series prediction \cite{wang2025sparse}. However, the cascaded application of reservoirs inherently leads to the accumulation of redundant information \cite{wang2025interlayer}. Prior studies on Deep ESN dynamics have remained empirical and largely decoupled from generalization capacity, focusing instead on interlayer scaling \cite{gallicchio2019richness} or the echo state property \cite{shen2025growing,gallicchio2018design}. In contrast, our work provides a formal mathematical characterization of Deep ESN behavior, coupled with an empirical study of its generalization capacity.

To mitigate the redundancy issue, several dimensionality reduction and supervised pruning strategies have been explored. 

Regarding dimensionality reduction, techniques related to principal component analysis (PCA) \cite{kramer1993localization} dominate the literature. PCA defines the effective dimension as the number of eigenmodes of the correlation matrix that capture most of the variance, with the threshold typically selected through validation. In our analysis, we use the participation ratio, which is a more robust concept that measures the concentration of the eigenvalue distribution as a ratio of the first and second moments \cite{recanatesi2022scale}. For example, \cite{bianchi2017bidirectional} applied PCA to compress bidirectional reservoir states before feeding them into a multi-layer perceptron trained with dropout for the task of multivariate time series classification. Additionally, \cite{wang2025interlayer} proposed a compressed sampling approach between layers to reduce dimensionality in Deep ESNs.

Regarding supervised pruning, \cite{gao2023dynamic} defines an ensemble within a Deep ESN that trains independent readout modules per layer to filter out representations with low learned weights. \cite{shen2025growing} also proposes a supervised algorithm to improve reservoir representation. It introduces a control scheme for network depth based on mutual information between a pool of candidates and the target. These candidates are randomized latent features optimized to encode the target. In addition, \cite{na2022hierarchical} enforced sparsity directly on the linear readout mapping using an $L_0$ norm penalty optimized via a monotone accelerated proximal gradient. 

In contrast to our dropout framework, these approaches only refine the forward pass, neglecting the necessary analytical adaptation of the closed-form solution to such stochastic or structural changes.

\subsection{Dropout}

Dropout \cite{srivastava2014dropout} is a regularization technique that prevents overfitting by randomly masking neurons during training. Similar to our analysis, the intuition behind layer-wise dropout in deep neural networks suggests utilizing lower dropout rates for input layers (direct combinations of data features) and higher rates for dense hidden layers to counteract progressive capacity expansion and the risk of overfitting. In addition, there is evidence of the synergy between depth and dropout. For instance, probabilistic inference frameworks have been proposed to balance network depth and dropout regularization in multilayer perceptrons and convolutional networks \cite{kc2021joint}.

In reservoir computing, some methods use dropout as a proxy for uncertainty quantification related to data features rather than as a regularizer. \cite{atencia2020uncertainty} applied Monte Carlo Dropout to ESNs during the inference phase to estimate empirical predictive uncertainty. To handle missing input features, \cite{bacciu2017dropin} integrated dropout for input neurons into a recursive least squares algorithm. Additionally, \cite{wang2022echo} applied the biased dropout algorithm \cite{poernomo2018biased} to ESNs. This method clusters neurons into high and low activation groups based on the median, with retention weights for each group tuned as hyperparameters. 

Despite these advances, the explicit mathematical role of dropout as an adaptive regularizer for hierarchical reservoirs remains unexplored. Standard Deep ESN training typically relies on ridge regression (Tikhonov $L_2$ regularization), which imposes an isotropic Gaussian prior on the readout weights. This penalty uniformly shrinks coefficients but fails to address the highly correlated, noise-amplifying collinearities generated by the depth of the Deep ESN. Similar to the derivation of dropout for linear regression in \cite{srivastava2014dropout}, we transform the implicit stochastic regularization effect of dropout into an explicit deterministic, closed-form variance penalty specifically tailored for adaptive dropout probabilities. These dropout probabilities can be data-dependent, as we use either intra-layer or inter-layer reservoir-neuron redundancy to define the retention probabilities. Previously, correlation-based structural dropout has been successfully applied to convolutional neural networks \cite{zeng2021correlation}. 

In conclusion, to the best of our knowledge, this is the first formal analysis of Deep ESNs showing how adaptive, depth-dependent, and redundancy-aware dropout acts as a regularizer that conditions and stabilizes the Deep ESN readout.

this is the first formal analysis of Deep ESNs that shows how adaptive, depth-dependent, and redundancy-aware dropout acts as a regularizer to condition and stabilize the readout of Deep ESNs.

\section{Preliminaries}

\subsection{Echo State Network}

\begin{figure}[h!]
   \centering
    \includegraphics[scale=0.35]{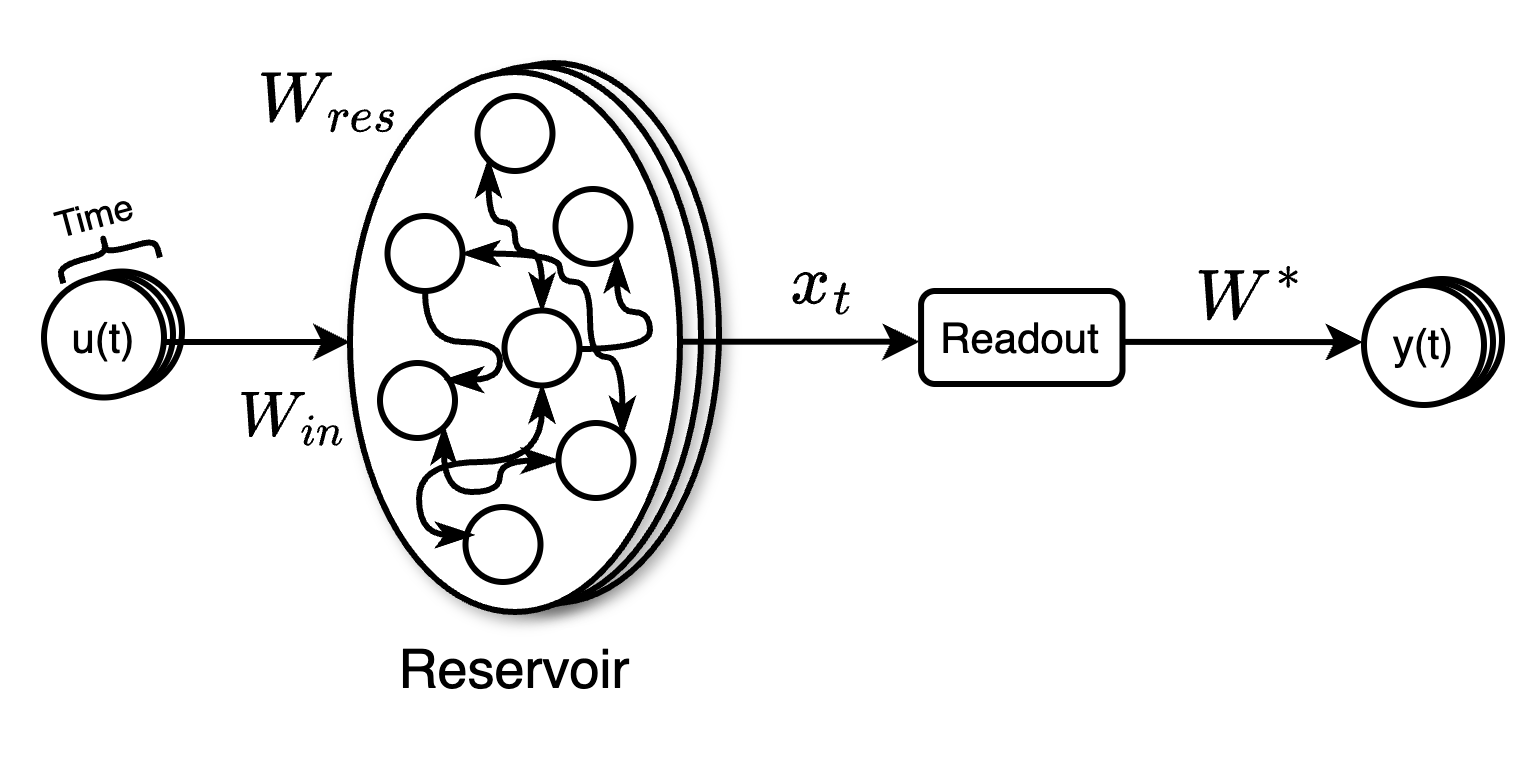}
   \caption{Echo State Network architecture diagram. $W^*$ corresponds to the linear readout.}
    \label{fig:ESN_DIAGRAM}
\end{figure}

Reservoir Computing introduces a computationally efficient paradigm for training recurrent neural networks. An echo state network (ESN) \cite{jaeger2007optimization} consists of a reservoir and a trainable linear readout. The reservoir maps the input signal ${u}_t \in \mathbb{R}^{d_i}$ to a high-dimensional non-linear state space ${x}_t \in \mathbb{R}^{d_r}$, according to the update rule:
\begin{equation}\label{eq: esn}
  {x}_t = (1-\alpha){x}_{t-1} + \alpha \tanh\left({W}_{in}{u}_t + {W}_{res}{x}_{t-1}\right)
\end{equation}
where $\alpha \in (0, 1]$ is the leakage rate, ${W}_{in}$ is the input to reservoir matrix, and ${W}_{res}$ is the recurrent reservoir matrix. Both matrices are randomly generated according to a uniform distribution. Importantly, the reservoir matrix is normalized by its spectral radius (maximum eigenvalue) to satisfy the echo state property \cite{gallicchio2018chasing}, which guarantees that the dynamics are determined solely by the driving signal, not by the initial conditions \cite{singh2025contraction}. Fig.~\ref{fig:ESN_DIAGRAM} illustrates the architecture of an ESN.

\subsection{Deep Echo State Network} \label{sec: DeepESN}
\begin{figure}[h!]
   \centering
    \includegraphics[scale=0.3]{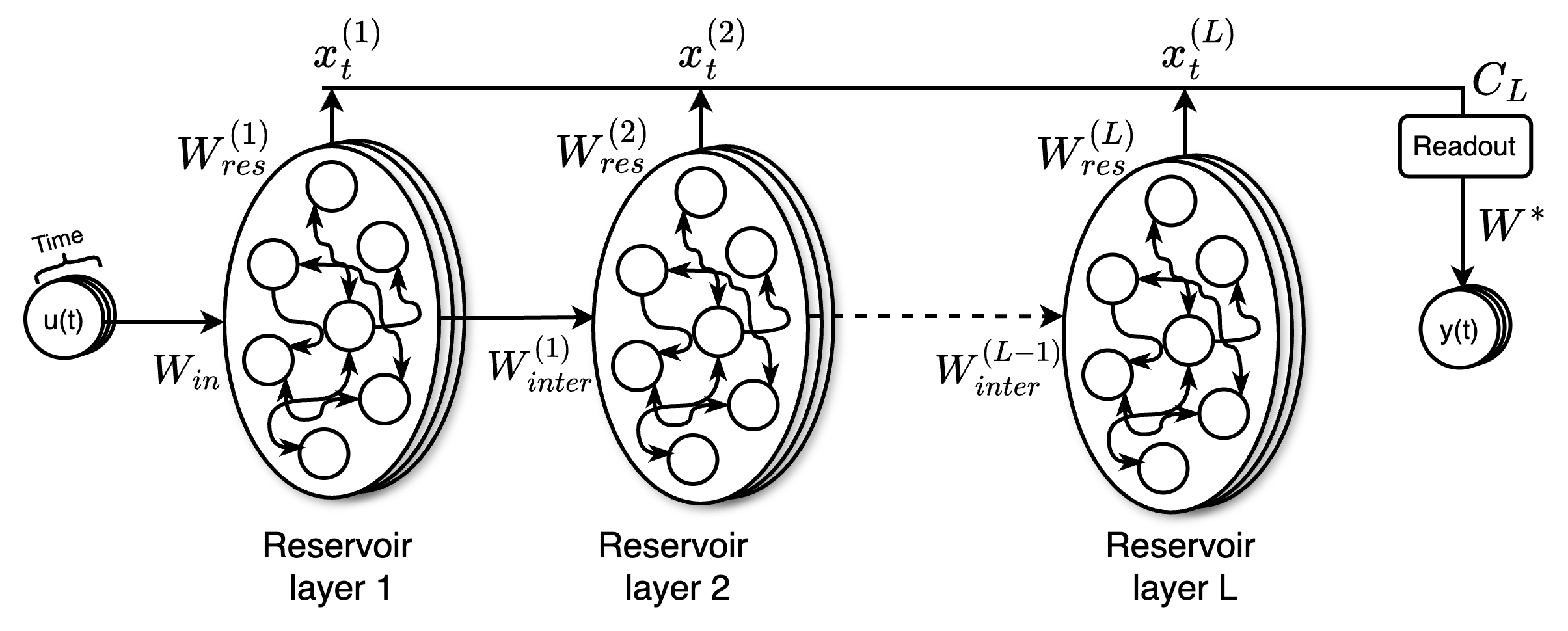}
   \caption{Deep Echo State Network architecture diagram.}
    \label{fig:DESN_DIAGRAM}
\end{figure}

To capture multiple timescales and hierarchical representations, a Deep ESN stacks $L$ reservoir layers \cite{gallicchio2017deep}. The state transition for the $l$-th layer at time $t$, denoted ${x}^{(l)}_t \in \mathbb{R}^{d_r}$, is governed by:
\begin{align}
  {x}^{(1)}_t &= (1-\alpha){x}^{(1)}_{t-1} + \alpha \tanh\left({W}_{in}{u}_t + {W}^{(1)}_{res}{x}^{(1)}_{t-1}\right) \\
  {x}^{(l)}_t &= (1-\alpha){x}^{(l)}_{t-1} + \alpha \tanh\left({W}^{(l-1)}_{inter}{x}^{(l-1)}_t + {W}^{(l)}_{res}{x}^{(l)}_{t-1}\right), \quad \forall l > 1
\end{align}
where $W_{inter}$ is analogous to the input matrix. To satisfy the echo state property, each reservoir matrix is normalized by its spectral radius \cite{gallicchio2018design}. The final feature representation ${C_L} \in \mathbb{R}^{T \times L \cdot d_r}$ is obtained by concatenating the states of all layers. Fig.~\ref{fig:DESN_DIAGRAM} illustrates the architecture of the Deep ESN.

\subsection{Closed-Form Solution}

Training a Deep ESN is restricted to learning a linear projection to the target, also known as the readout. Given target outputs ${Y} \in \mathbb{R}^T$, the standard objective is the minimization of the squared error with Tikhonov regularization (ridge regression):
\begin{equation}
  \mathcal{J}_{ridge}({W}) = \|{Y} - {C_L}{W}\|_2^2 + \lambda_{ridge} \|{W}\|_2^2 ,
\end{equation}
where $\lambda_{ridge}$ is a hyperparameter. This optimization problem has a closed-form solution:
\begin{equation}
  {W}^* = ({C_L}^T {C_L} + \lambda_{ridge}{I})^{-1}{C_L}^T {Y}.
\end{equation}

\section{Methods}

This section develops the components of our analysis of the dropout technique in Deep ESNs. We begin by characterizing the effective rank and redundancy present across the different layers of the model. Then, we examine dropout as a regularization technique. Building on these insights, we introduce several variants of tailored dropout for Deep ESNs.

\subsection{Analysis of Deep ESNs}\label{sec:ana_of_DESN}

We primarily use a measure of the effective rank (equal to the number of nonredundant eigenvalues \cite{o2022information}) of the covariance matrix per layer to analyze the evolution of hierarchically connected reservoirs. The Participation Ratio \cite{gao2017theory} (PR) of a positive semidefinite covariance matrix $\Sigma$ is defined as: $S(\Sigma) = \left(\mathrm{Tr}(\Sigma)\right)^2 / \mathrm{Tr}\left(\Sigma^2\right)$. The participation ratio has been widely used to characterize neural dimensionality in both biological and artificial systems \cite{gao2017theory,o2022information, xie2025slow}. It measures how many orthogonal directions the layer activity spans, using second order statistics of the latent state. Its value ranges from $1$ (all variance in one mode) to $d_r$ (uniform or isotropic variance).

Prop.~\ref{prop:pr} shows that the effective rank of hierarchical reservoirs strictly increases with network depth.

\begin{proposition}\label{prop:pr}

 Let $\Sigma_l = \mathbb{E}[x_t^{(l)} (x_t^{(l)})^T]$ be the steady-state covariance matrix of the neuronal activations in layer $l$. The participation ratio increases with depth:
  \begin{equation}
    S(\Sigma_{l+1}) > S(\Sigma_l)
  \end{equation}
Furthermore, the asymptotic behavior is upper-bounded by the reservoir size:
 \begin{equation}
    \lim_{l \to \infty} S(\Sigma_l) = d_r
  \end{equation}
  
Correspondingly, the squared coefficient of variation of the eigenvalues strictly decreases with network depth:
  \begin{equation}
    \text{CV}(\Sigma_{l+1})^2 < \text{CV}(\Sigma_l)^2
  \end{equation}
  
\end{proposition}

The proof can be found in~\ref{sec:proof_pr}. This proposition establishes that, as signals propagate through successive reservoir layers, the random dynamics tend to relax the eigen distribution toward a more isotropic distribution, thereby increasing the effective rank. In other words, the sequence of covariance eigenvalues is continuously compressed relative to its mean (lower coefficient of variation), thus uniformly exploring all latent dimensions, which reduces dependence among dimensions, or equivalently, reduces the intra-layer redundancy with network depth.

However, the performance of a Deep ESN is conditioned by the global redundancy among the layers in the readout. The following proposition, Prop.~\ref{prop:cond_monotone} shows that the condition number increases with the concatenation of layers.

\begin{proposition}\label{prop:cond_monotone}
 Let ${C}_{l}$ be the concatenated state matrix of a DeepESN with $l$ layers. Then, using the 2-norm condition number $\kappa({X}) = \sigma_{\max}({X})/\sigma_{\min}({X})$, we obtain the following: $\kappa({C}_{l+1}) \ge \kappa({C}_l).$
\end{proposition}

The proof of this proposition can be found in~\ref{sec:proof_cond_monotone}, which reflects a fundamental property of the condition number \cite{LI2026104026}. Unfortunately, a high condition number negatively impacts the readout. Moreover, greater network depth induces stronger cross-layer collinearity and amplifies readout variance, ultimately compromising performance.

\begin{figure}[ht]
   \centering
    \includegraphics[scale=0.4]{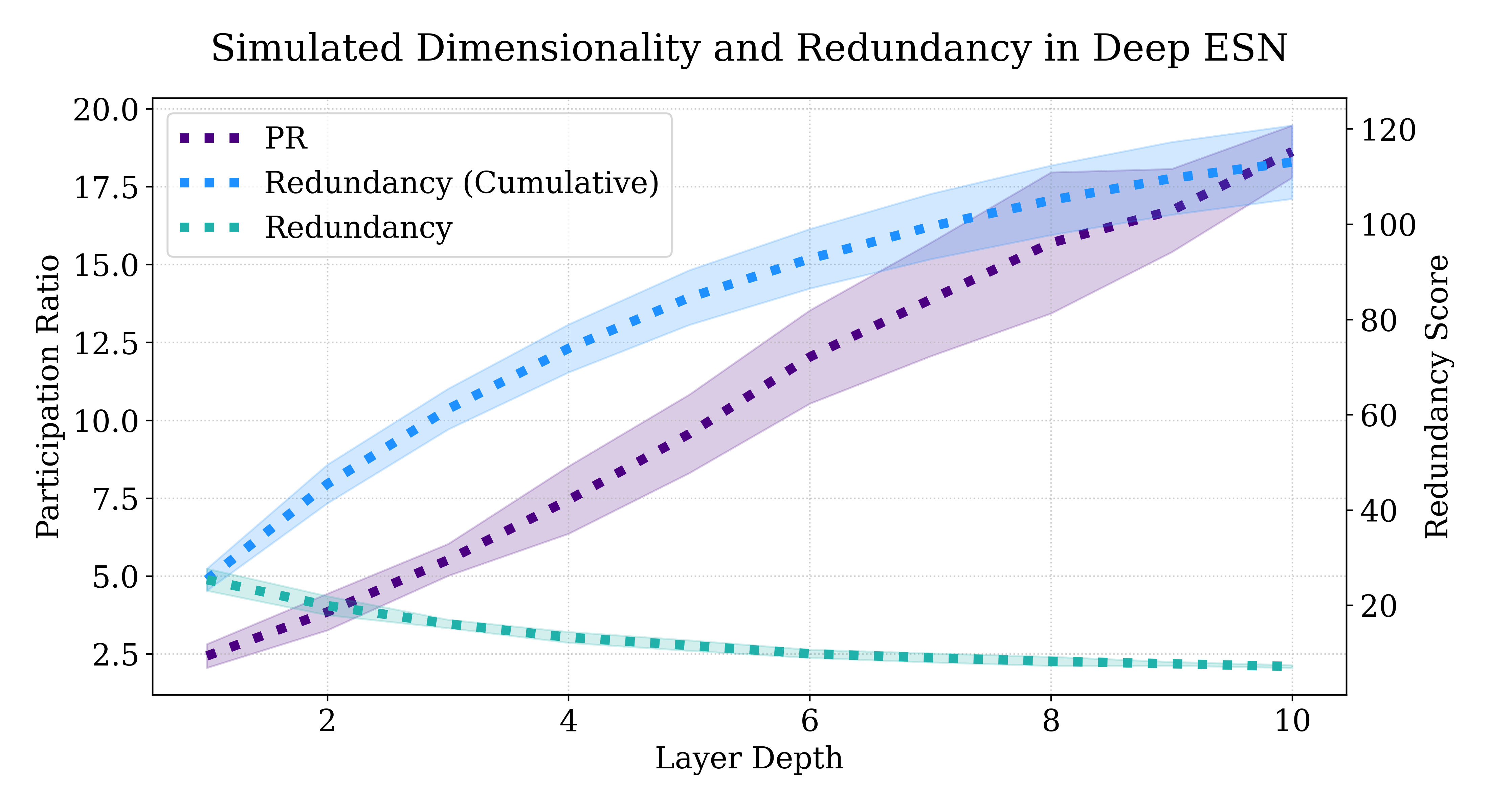}
   \caption{Forward pass properties of a Deep ESN of ten layers, fifty neurons, leak rate of one, and spectral radius of $0.9$ per layer. Participation ratio (PR=$S(\Sigma)$) and redundancy are calculated per layer. Redundancy (Cumulative) is applied to the concatenated reservoirs. The interval width represents variability across ten reservoir realizations. }
    \label{fig:simulatio}
\end{figure}

In Fig.~\ref{fig:simulatio}, we provide empirical evidence supporting these technical insights. In this figure, we observe that the analyzed properties of Deep ESNs align with the practical trends of redundancy and participation ratio. These insights also align with previous studies suggesting that, in Deep ESNs, the filtering effect becomes more pronounced in deeper layers \cite{pinna2025deep,gallicchio2017hierarchical}. Therefore, as cascaded filtering erases input variance, the reservoir's state space tends to collapse into the isotropic geometry inherent in its random nature.

For our simulation, and later in some of our proposals, we make use of redundancy. Redundancy is quantified via the linear sum of off-diagonal Pearson correlations. To ensure scale invariance and mathematical stability, the temporal activations $x_j^{(l)}$ are first statistically standardized as $z_i^{(l)}$. The linear redundancy score is then:

\begin{equation}\label{eq:redundancy}
\rho^{(l)}_j= \sum_{k \neq j} |R_{jk}|, \quad \text{where} \; R_{jk} = \dfrac{(z_j^{(l)})^T {z}^{(l)}_k}{||z_j^{(l)}||\; ||z_k^{(l)}||}. 
\end{equation}

This metric quantifies the average amount of shared information among neurons, with larger values indicating stronger intra-layer correlation and, therefore, higher redundancy. Note that to measure the inter-layer redundancy in $C_L$, it is sufficient to iterate over the $L\cdot d_r$ neurons.

\subsection{Dropout as Regularization}\label{sec:drop_as_reg}

Motivated by our analysis, we propose to study the role of dropout in Deep ESNs. An adaptive, layer-aware dropout mechanism is needed to regularize and eliminate redundant inter- and intra-layer degrees of freedom created by concatenation, while maintaining the high-rank representations of each individual layer.

Prop.~\ref{prop:dropout} provides a deterministic closed-form solution obtained by analytically marginalizing the Bernoulli mask associated with a dropout framework applied to a Deep ESN. 

\begin{proposition} \label{prop:dropout}
  Let ${R} \in \mathbb{R}^{T \times D}$ ($D:= L \cdot d_r$) be a stochastic noise mask where entries $R_{ij} \sim \text{Bern}(p_j)$ are drawn from the probability vector ${p} \in (0, 1]^D$. The new optimization problem with parameter $\lambda_{ridge} > 0$ is:
  \begin{equation}
    W^* = \operatorname*{argmin}_{W} \, \mathbb{E}_{R} \left[ \| Y - (C_L \circ R) W \|_2^2 \right] + \lambda_{\mathrm{ridge}} \|W\|_2^2,
  \end{equation}
    where $\circ$ denotes the element-wise product. This admits a deterministic closed-form solution given by:
  \begin{equation}\label{eq:closed-form-solution-dropout}
    {W^*} =  \left( {P}{C_L}^T {C_L}{P} + {\Lambda} + \lambda_{ridge}{I} \right)^{-1}({P}{C_L}^T {Y})
  \end{equation}
  where ${P} = \text{diag}(p_j)_{j=1}^D$ is a preconditioner and ${\Lambda} = \text{diag}\left( \|{x}_j\|_2^2 \cdot p_j(1-p_j) \right)_{j=1}^D$ is the induced variance penalty matrix.
\end{proposition}

\begin{figure}[h]
    \centering
    \includegraphics[width=0.8\linewidth]{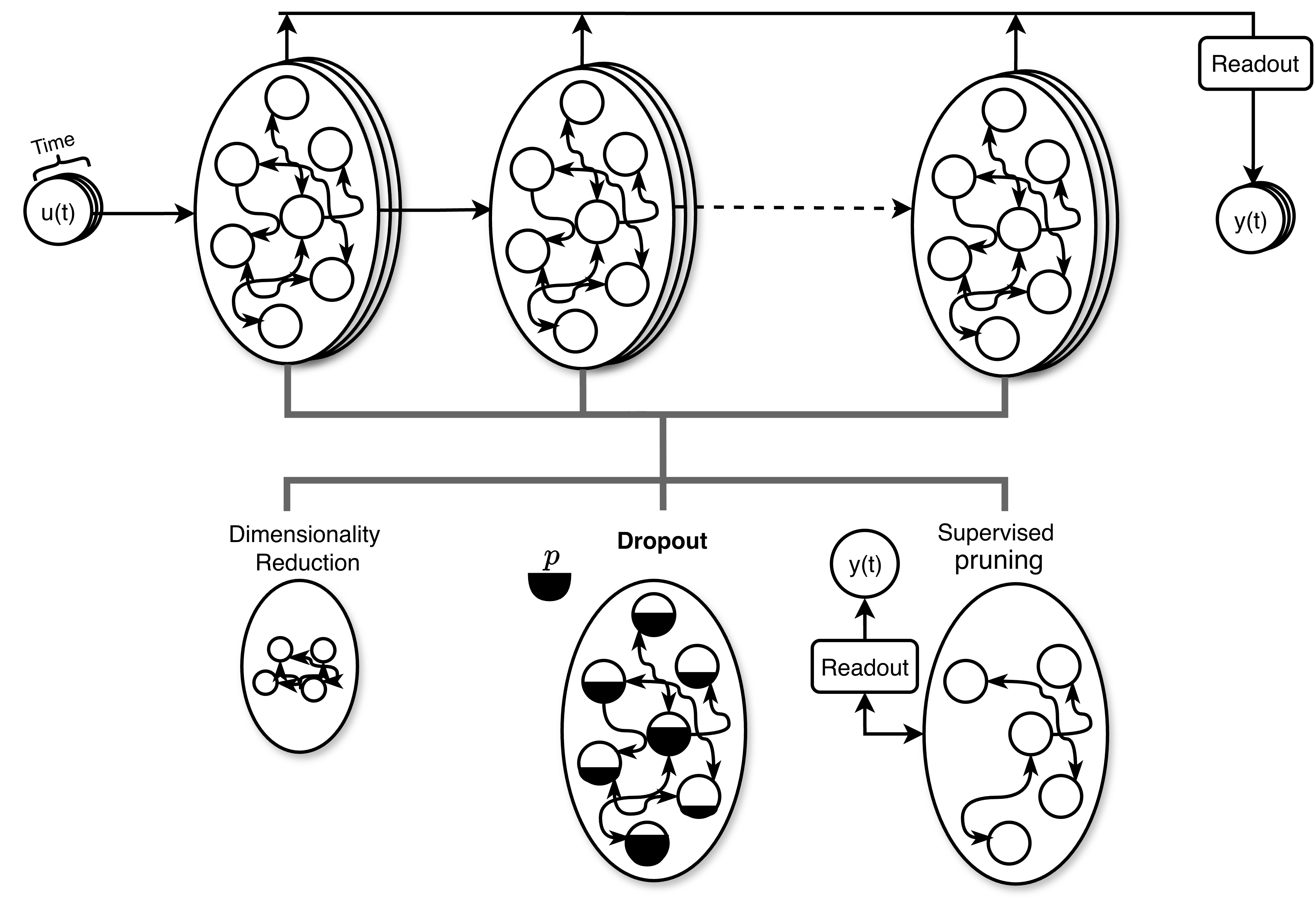}
    \caption{Overview of the dropout application to Deep ESN. The time series is processed sequentially through multiple stacked reservoirs. The states from all layers are concatenated to the readout that produces the prediction. Each reservoir can be improved with any of the three options illustrated. Dimensionality reduction compresses the reservoir states. Dropout corresponds to a multiplication per neuron. Supervised pruning or feature selection removes less important neurons based on individual prediction error.}
    \label{fig:diagram}
\end{figure}

Dropout in our closed-form solution acts as both a preconditioner ($P$) and a regularizer ($\Lambda$) that depends on the retention per neuron $p_j$, which can be defined using different intra- or inter-layer strategies. We illustrate and compare the application of Dropout to Deep ESN in Fig. \ref{fig:diagram}. Importantly, we are interested in understanding the role of dropout in Deep ESNs with respect to their generalization capability. Since forecasting tasks usually involve multiple sources of uncertainty, both the preconditioner and regularizer characterizations are essential for adapting the readout to rely on stable patterns and avoid overfitting to noise.

Prop.~\ref{prop:dropout} can be viewed as a generalization of conventional dropout for deep neural networks applied to linear regression \cite{srivastava2014dropout}. We refer to the conventional method as Unif. when we impose a uniform probability ${P} = p{I}$ with $p$ a fixed validated hyperparameter.

\subsection{Proposals}\label{sec:proposals}

As established, the reservoirs in Deep ESNs may contain both useful hierarchical features and redundant features. Dropout offers an opportunity to downweight features with high redundancy scores while preventing the retention probabilities from collapsing to zero. In the following subsections, we present different alternatives for defining adaptive retention probabilities.

\subsubsection{Linear and non-linear redundancy}

On the one hand, \eqref{eq:redundancy} defines linear redundancy using intra-layer correlation or similarity between neurons. On the other hand, to capture non-linear dependencies, we define a redundancy metric based on Mutual Information (MI), denoted by $I$. However, computing exact MI is generally intractable in high-dimensional settings. We therefore approximate it by assuming that the joint distributions are Gaussian, i.e., $(z_j, z_k)$ follows a bivariate normal distribution. Mutual information can then be expressed through entropy decomposition:

\begin{equation}\label{eq:12}
    I({z}_j, {z}_k)  = H({z}_j) + H({z}_k) - H({z}_j, {z}_k), 
\end{equation}
where entropy is defined as $H(X) = -\mathbb{E}[\ln p(X)]$. Since each marginal satisfies $z_i \sim \mathcal{N}(0,1)$, we have $H(z_i) = \frac{1}{2} \ln(2\pi e)$. For the joint distribution, we obtain
$H(z_j, z_k) = \ln(2\pi e) + \frac{1}{2} \ln \left(\det(\Sigma)\right)$, where the covariance matrix is given by $\Sigma = \begin{bmatrix} 1 & R_{jk} \\ R_{jk} & 1 \end{bmatrix}$, with $R_{jk}$ denoting the correlation coefficient between $z_j$ and $z_k$.
Substituting these expressions into \eqref{eq:12} yields

\begin{equation}
      I({z}_j, {z}_k)  =\frac{1}{2} \ln(2\pi e)+ \frac{1}{2} \ln(2\pi e) - \ln(2\pi e) - \frac{1}{2} \ln \left( \det\begin{bmatrix} 1 & R_{jk} \\ R_{jk} & 1 \end{bmatrix}\right),
\end{equation}
thus, under the Gaussian assumption, mutual information depends only on the correlation coefficient

\begin{equation}
      I({z}_j, {z}_k)  =-\frac{1}{2} \ln(1 - R_{jk}^2).
\end{equation}

Consequently, the aggregate MI-based redundancy score is defined as follows:

\begin{equation}\label{eq:non-linear-red}
    \rho_j^{(l)}=-\frac{1}{2} \sum_{k \neq j} \ln(1 - R_{jk}^2).
\end{equation}
Compared to the linear metric \eqref{eq:redundancy}, this non-linear metric \eqref{eq:non-linear-red} yields higher redundancies and rapidly treats less similar features as nonredundant. 

In the following subsections, we use $\rho$ to denote either linear or non-linear redundancy.

\subsubsection{Hyperbolic retention rule}

Following the motivation developed in Sec.~\ref{sec:ana_of_DESN}, to enforce a hierarchical retention mechanism, we would like to have an inverse proportion between the probability of retention $p_j$ and the redundancy $\rho_j$. Under the mathematical formalization of this principle, a hyperbolic retention rule naturally emerges. The two parameters in this function enable modeling a wide range of behaviors. We treat full retention ($p_j = 1$) as the ideal default state and penalize deviations from it, which is mathematically formulated as minimizing $-ln(p_j)$. However, a naive optimization problem could minimize $\rho\cdot p - \ln(p)$, which yields an unbounded optimal value $p^*= 1/\rho$ for low redundancies. A more appropriate choice is to use the Bregman divergence with the generator associated with our ideal default state $-\ln(p)$. Consequently, an appropriate choice is given by $D(p_j \parallel 1) = p_j - \ln(p_j) - 1$. Therefore, we define a regularized optimization problem that minimizes the redundancy-weighted retention probability, penalized by this divergence. 

Considering normalized redundancy scores $\tilde{\rho}_j^{(l)} \in [0,1]$ and a redundancy sensitivity parameter $\lambda_l \ge 0$, we formalize the expected behavior in the following layer-based optimization problem:

\begin{equation}
  \min_{{p}^{(l)} \in (0,1]^{d_r}} \sum_{j=1}^{d_r} \lambda_l \, \tilde{\rho}_j^{(l)} p_j^{(l)} + \sum_{j=1}^{d_r} \left( p_j^{(l)} - \ln\left(p_j^{(l)}\right) - 1 \right).
\end{equation}

Since the objective is convex, the global minimum is found by setting the partial derivatives to zero: $\lambda_l \, \tilde{\rho}_j^{(l)} + 1 - 1/{p_j^{(l)}} = 0$. Rearranging this yields a deterministic, closed-form hyperbolic retention rule:

\begin{equation}\label{eq:hyperbolic_p}
  p_j^*(\lambda_l) = \frac{1}{1 + \lambda_l\, \tilde{\rho}_j^{(l)}}
\end{equation}
Since $\lambda_l \ge 0$ and $\tilde{\rho}_j^{(l)} \ge 0$, the retention probability $p_j^*$ is strictly bounded in $(0, 1]$ and preserves the desired behavior: high redundancy implies low retention, while uncorrelated features approach full retention. The introduced parameter $\lambda_l$ controls the sensitivity of the decorrelation penalty, enabling a diverse range of decreasing rates. This parameter can be treated as a fixed hyperparameter (a.k.a. Fix.) or optimized dynamically to meet a layer-specific expected density (a.k.a. Opt.). 

\subsubsection{Fix. regime} \label{sec:fix}

In this regime, $\lambda$ is treated as a fixed hyperparameter determined using validation error. A higher $\lambda$ forces the network to drop redundant features more aggressively. Note that $p_j^*(\lambda)$ is defined for each neuron. Thus, the Fix. regime does not consider the dropout rates of other neurons. This method can also be applied to attack inter-layer redundancies (a.k.a global). To prune redundancy across layers, $\tilde{\rho}_j$ is computed over the concatenated state matrix ${C_L}$. 

\subsubsection{Opt. regime}\label{sec:opt}

In contrast, The Opt. regime finds $\lambda_l$ by integrating information about the dropout rates of the other neurons toward a desired expected density $\tau_l$. To achieve this, we match the average of the retention probabilities to the desired density.

\begin{equation}\label{eq:opt-lambda}
  g(\lambda_l) = \frac{1}{d_r} \sum_{j=1}^{d_r} \left( p_j^*(\lambda_l) \right) - \tau_l.
\end{equation}

We employ Brent's method \cite{brent1971algorithm} to define $\lambda_l$ as the root of $g(\lambda_l)=0$. This acts as a guided, unsupervised feature selection mechanism embedded within the regularization. Note that this regime can also be implemented globally, where the variables $\tilde{\rho}_j$ and $g(\lambda)$ are computed over the concatenated state matrix $C_L$.

\section{Experimental Setup}

To systematically understand the role of dropout in Deep ESNs, the experimental evaluation is divided into two distinct phases. First, we define controlled forecasting experiments on three well-known dynamical systems. Second, we assess our models on ten real-world manufacturing energy consumption records. All our experiments are publicly available\footnote{\url{https://github.com/MariodotR/Dropout-in-Deep-ESN.git}}.

\subsection{Controlled Forecasting Benchmarks}\label{sec:controlled_exp}

To validate the generalization of the proposed dropout variants, we conducted a comprehensive evaluation across three time-series benchmarks: Mackey-Glass, Narma10, and Multiple Superimposed Oscillators (MSO).
\begin{itemize}

 \item  The Mackey-Glass dataset is generated using the time-delay differential equation:
\begin{equation}
  \frac{dx}{dt} = \frac{0.2 x(t-17)}{1 + x(t-17)^{10}} - 0.1 x(t) \;; \; x(0)=1.2 .
\end{equation}
The series is integrated using the Euler method and normalized via Z-score standardization.

 \item  The NARMA10 benchmark is generated using the 10th-order Nonlinear AutoRegressive Moving Average (NARMA) system. Following the standard formulation, we sample an input sequence $u(t) \sim \mathcal{U}(0,0.5)$ (for reproducibility, it is generated with a fixed random seed) and produce the target output $y(t)$ via:
\begin{equation}
  y(t+1) = 0.3y(t) + 0.05y(t)\sum_{i=0}^{9} y(t-i) + 1.5u(t)u(t-9) + 0.1,
\end{equation}
with initial conditions $y(t)=0$ for $t\le 9$.

 \item  The Multiple Superimposed Oscillators (MSO) benchmark is constructed as a deterministic, quasi-periodic signal obtained by superimposing five sinusoids:
\begin{equation}
  y(t) =  \sin(0.2 t)+\sin(0.311 t)+\sin(0.42 t)+\sin(0.51 t)+\sin(0.63 t).
\end{equation}
This yields a rich spectrum with non-repeating dynamics over the finite observation horizon.

\end{itemize}

For these three systems, we define a controlled experiment that introduces additive white Gaussian noise $\epsilon \sim \mathcal{N}(0, \sigma_{noise}^2)$ to the targets during training with $\sigma_{noise} \in [0.1, 0.25, 0.4,0.55, 0.7]$. The data is partitioned into training ($1500$ time steps), validation ($500$ time steps), and testing ($500$ time steps) subsets. In this manner, we can measure the model's capacity and resilience in learning the ground truth patterns under increasing uncertainty. Fig.~\ref{fig:systems} (see Appendix D) presents the progressive challenge of five tasks per system.
  
\subsection{Industrial Energy Demand Forecasting}\label{sec:industrial_exp}

To evaluate our methods in a real-world application, we use an open-source collection of ten time-series datasets on energy consumption in manufacturing industries from South Korea \cite{factories}: Metal (M1-M3), Steel (S1-S2), Cement (C1-C2), Forge (F1-F2), and Paper (P). These datasets have also been employed in prior research \cite{MALLEA2026110854,baek2025data,khan2025attention,moon2024long}.

The experimental dataset comprises minute-interval observations starting on March 1, 2019, and extending through late September of the same year. To mitigate the influence of anomalous observations, extreme values are discarded by excluding data falling outside the interval bounded by the first and ninety-ninth percentiles. These minute-resolution records are subsequently aggregated into hourly averages. To ensure a continuous temporal sequence, any remaining gaps in the hourly data are resolved through linear interpolation using the nearest temporal neighbors. Following this step, the time series is standardized to achieve a common scale. Finally, model validation is performed using a five-fold sequential time-series split. This cross-validation framework systematically expands the historical training horizon across successive folds while reserving a subsequent, chronologically consistent window of uniform size for performance evaluation Fig.~\ref{fig:manufacturers} in appendix D presents these highly non stationary time series. Forecasting these time series is both relevant for planning and challenging due to multiple sources of uncertainty and their continuous non-linear behavior.

\subsection{Evaluation Metrics}

For the controlled forecasting benchmarks, the performance is measured using two error metrics and one uncertainty metric. The error metrics correspond to the Root Mean Square Error (RMSE) and its normalization by the average of the ground truth signal during the test period (NRMSE). For both RMSE and NRMSE, we report statistical significance using a signed-rank test. The uncertainty metric is the Confidence Interval Error (CI Error) \cite{MALLEA2026110854}, derived from an ensemble of ten different realizations of the reservoir. CI Error favors prediction intervals that are as narrow as possible while still containing the true value. Therefore, a lower CI Error implies better independence from the reservoir initialization.

For industrial energy demand forecasting, we define a one-hour-ahead forecasting task based on past observations spanning less than one year. To provide meaningful results, these tasks are evaluated over two weeks ($24\cdot 14= 336$ predictions) without uncertainty propagation, that is, we always consider that the previous hours are available to make predictions. We compute the $\mathrm{RMSE}$ \eqref{eq:rmse} and $\mathrm{MSE}$ per day ($24$ predictions). We report the mean \eqref{eq:mean-rmse} and minimum \eqref{eq:min-rmse} values among the $|T|=14$ evaluation days, denoted by the set $T$, to gain practical insights into the error distributions. These metrics are reported as a percentage after normalization by the average ground truth values during the evaluation days $\bar{y}$, because the energy magnitudes are diverse among different manufacturers. 

\begin{subequations}
\begin{align}
    \mathrm{RMSE}_i &= \sqrt{\frac{1}{24}\sum_{t=1}^{24} (y_t-\hat{y}_t)^2 } \label{eq:rmse}\\
    \text{mean RMSE}&= \left(\frac{1}{|T|}\sum_{i\in T} \mathrm{RMSE}_i \right) \dfrac{100\%}{\bar{y}} \label{eq:mean-rmse} \\
        \text{minimum RMSE}&= \left( \min_{i\in T} \mathrm{RMSE}_i \right) \dfrac{100\%}{\bar{y}} \label{eq:min-rmse}, 
\end{align}
\end{subequations}

where $y_t$ and $\hat{y_t}$ denote the prediction and ground truth values, respectively. Finally, $\mathrm{MSE}$ corresponds to the square of $\mathrm{RMSE}$. To preserve the normalization in this scenario, the mean and minimum $\mathrm{MSE}$ are normalized by the square of $\bar{y}$. Note that $\mathrm{MSE}$ is more sensitive to large errors (above $1\%$) than $\mathrm{RMSE}$, and vice versa below $1\%$.

\subsection{Models Details}

For the controlled forecasting benchmarks, experiments were implemented using a Deep Echo State Network with $L=6,8,$ and $10$ layers, $d_r=50$ neurons per layer, the spectral radius was fixed at $0.99$, the ridge penalty $\lambda_{ridge}=10^{-2}$, and leak rate $\alpha=1$. Hyperparameters were selected via grid search based on the validation set RMSE: 

$$\lambda\in [0.1,0.3,0.5,0.7,0.9,1.1,1.3] ; \; p \wedge \tau \in [0.01,0.1, 0.3, 0.5, 0.7, 0.9,0.99].$$

We conduct a study using sixteen variants as ablations of the dropout components in Deep ESN. Tab.~\ref{tab:method_summary} summarizes them. The standard method corresponds to the Deep ESN trained with Tikhonov regularization. Unif. is the application of the standard dropout technique, where the retention probability $p$ is fixed and uniform. We also consider two retention tendencies: Prog. (increasing $p$ with network depth) and Inv. (decreasing $p$ with network depth). Prog. is implemented as equidistant values equal to the number of layers between $p$ and $0.9$, whereas Inv. is determined by the inverted sequence. Note that the grid for $p$ considers $0.9$ and $0.99$, which correspond to a uniform strategy and a mildly decreasing strategy, respectively. For instance, for Prog., if the validated hyperparameter is $p=0.01$, it corresponds to an increasing retention tendency $p^{(1)}=0.01, \dots ,p^{(L)}=0.9$ (reducing dropout as depth increases), or if $p=0.99$, then we have high retention values that decrease with $p^{(1)}=0.99, \dots ,p^{(L)}=0.9$. Conversely, for Inv., validating a value of $p=0.01$ means that dropout increases with depth as depth increases $p^{(1)}=0.9, \dots ,p^{(L)}=0.01$. Additionally, our variants can be applied globally to the concatenated reservoir states or per layer, as described in the previous section. This decision implies that we define strategies to mask neurons based on inter- or intra-layer criteria. Methods that apply dropout without considering redundancy are labeled as independent in the dropout scope column. Redundancy can be calculated in a linear or non-linear manner, according to equations \eqref{eq:linear_map_cov} and \eqref{eq:non-linear-red}, respectively. Finally, the redundancy sensitivity parameter $\lambda$ can be validated as a hyperparameter (Sec.~\ref{sec:fix}) or by considering a pre-fixed level of density $\tau$ (Sec.~\ref{sec:opt}). When Opt. is applied, the hyperparameter $\tau$ can be selected using the same strategies as for $p$: Unif., Prog. or Inv. 

\begin{table}[t]
  \centering
  \resizebox{\linewidth}{!}{%
  \begin{tabular}{lccccc}
    \toprule
    Method & Tikhonov reg. & Retention tendency & Dropout scope & Redundancy & Redundancy sensitivity\\
    \midrule
    Standard & \ding{51} & \ding{55}  & \ding{55} & \ding{55} & \ding{55}\\
    Unif. & \ding{51} & Uniform & Independent & \ding{55} & \ding{55}\\
    Prog. & \ding{51} & Progressive & Independent & \ding{55} & \ding{55}\\
    Inv. & \ding{51} & Inverse & Independent & \ding{55} & \ding{55}\\
    Global Fix. & \ding{51} & Uniform & Inter-layer & Linear & Hyperparameter\\
    Global Opt. & \ding{51} & Uniform & Inter-layer & Linear & Density\\
    Layer Opt. Unif. & \ding{51} & Uniform & Intra-layer & Linear & Density \\
    Layer Opt. Inv. & \ding{51} & Inverse & Intra-layer & Linear & Density\\
    Layer Opt. Prog. & \ding{51} & Progressive & Intra-layer & Linear & Density\\
    Layer Fix. & \ding{51} & Uniform & Intra-layer & Linear & Hyperparameter\\
    Global Fix. MI & \ding{51} & Uniform & Inter-layer & Non-linear & Hyperparameter\\
    Global Opt. MI & \ding{51} & Uniform & Inter-layer & Non-linear & Density\\
    Layer Fix. MI & \ding{51} & Uniform & Intra-layer & Non-linear & Hyperparameter\\
    Layer Opt. Unif. MI & \ding{51} & Uniform & Intra-layer & Non-linear & Density\\
    Layer Opt. Inv. MI & \ding{51} & Inverse & Intra-layer & Non-linear & Density\\
    Layer Opt. Prog. MI & \ding{51} & Progressive & Intra-layer & Non-linear & Density\\
    \bottomrule
  \end{tabular}}
  \caption{Summary of the investigated variants of dropout in Deep ESN.}
  \label{tab:method_summary}
\end{table}

For industrial energy demand forecasting, we extend the grids for $p \wedge \tau$ with the options $0.001,0.01, 0.99$ and $0.999$. We also set the reservoir size to $d_r=50$, a spectral radius of $0.9$, and the leak rate $1$. Since we expect different behavior for each manufacturer, we select the best number of layers $L$ from the grid $[5,6,7,8,9]$ 
and the ridge regularization $\lambda_{ridge}$ is selected from $[10^{-32}, 10^{-6}, 10^{-1}]$. 

Additionally, we compare our Dropout Deep ESN variants with the following baselines:
\begin{itemize}

\item Leaky ESN \cite{jaeger2007optimization}: An ESN is equivalent to a Deep ESN with one layer, but for a fair comparison, our ESN has $D= L  \cdot d_r$ neurons, where $L$ is the selected number of layers for each dataset. The leak rate $\alpha$ in \eqref{eq: esn} is validated from the grid $[0.2,0.4,0.6,0.8,1]$.

\item R-ESN \cite{strauss2012design}: A Leaky ESN with a ring topology initialization for the reservoir. A ring topology arranges the reservoir neurons in a cycle. The leaky integrator is validated as for Leaky ESN. The same number of neurons as a Leaky ESN is employed.

\item EuSN \cite{gallicchio2024euler}: Euler State Network (EuSN) is a non-dissipative reservoir computing, using the following equation: 
\begin{equation}
    x_t= x_{t-1}+ \alpha \tanh(W_{in} u_t + W_{res} x_{t-1}),
\end{equation}
where $W_{res}= W_h - \gamma I$ and $W_h=(W-W^T)$ with $W$ a random matrix. $W_h$ is a random antisymmetric matrix by construction and normalized by its spectral radius. The hyperparameters $\alpha$ and the explicit spectral calibration $\gamma$ are validated. The same grid as Leaky ESN is used for $\alpha$. $\gamma$ is searched in the grid $[0.01,0.1,1,3,6]$. The same number of neurons as a Leaky ESN is employed.

\item DRPedESN \& MRPedESN \cite{gao2023dynamic}: DRPedESN is a Deep ESN consisting of five layers, which sequentially prunes each reservoir layer and creates a final ensemble from them. Feature importance is computed via linear regression to select the most relevant reservoir activations for each layer. This percentage of the top most relevant neurons is validated using the following set $\{ (0.5+0.05\cdot i)\%\; | \; i=0,...,9\}$. A final model is trained using the concatenated states of all layers. For DRPedESN, the six predictions are dynamically combined using a selected aggregation metric ($InvS$,$Inv$, or $Softmax$) based on validation errors. MRPedESN corresponds to taking the mean of the six predictions.

\item Deep ESN PCA \cite{ma2017deep}: This is a Deep ESN with unsupervised encoders that retain high-dimensional projection capacity in a low-dimensional space defined by Principal Component Analysis (PCA). During validation, we use the criterion of minimum variance to define PCA per layer, which is selected from the list of values $[0.99,0.95,0.9,0.89,0.85,0.8]$.

\item Deep ESN IP \cite{gallicchio2018design}: A Deep ESN that incorporates Intrinsic Plasticity \cite{STEIL2007353} (IP) to adapt the reservoirs. The IP mechanism conducts unsupervised adaptation of the reservoir layers by maximizing the entropy of the unit activation distributions. This optimization tunes the individual units so that their activation profiles match a target Gaussian distribution characterized by a zero mean and a narrow variance ($\mu_{IP} = 0, \sigma_{IP} =0.01$). Deep ESN IP utilizes a stochastic gradient descent (SGD) algorithm during a few epochs ($10$) with a learning rate of $0.001$ to iteratively compute and update the specific gain and bias parameters for each unit across the hierarchical layers. 

\item Persistence \cite{emami2024buildingsbenchlargescaledataset900k}: This method uses the average consumption from the last four weeks at the same hour of the day as the prediction, serving as a simple yet often competitive benchmark for times series forecasting.

\item LSTM \cite{hochreiter1997long}: Long Short-Term Memory networks (LSTM) are a recurrent deep learning method that processes input sequences through specialized memory units with gating mechanisms. These sequential representations are subsequently mapped to deterministic point forecasts via a multilayer perceptron consisting of three fully connected layers that progressively reduce dimensionality before projecting to a single-element output ($64\to64\to32\to1$). The network parameters are optimized by backpropagation through time (BPTT) to minimize the mean squared error loss. This optimization is carried out over an iterative training schedule using mini-batch optimization of size ($32$), $0.001$ as learning rate, and an early-stopping mechanism monitored on a partitioned validation subset ($20\%$) to prevent overfitting (patience of $10$ over a maximum of $100$ epochs).

\item GRU \cite{cho2014properties}: The Gated Recurrent Units (GRU) are a deep learning method to model sequential data through a recurrent architecture, which is simpler than LSTM. The model is followed by the same multilayer perceptron described for the LSTM. The training procedure is the same as for LSTM.

\item  LSTM MCD \cite{lstmmcd}: This model extends the LSTM framework by incorporating Monte Carlo Dropout to provide probabilistic forecasts and quantify predictive uncertainty. The network preserves the LSTM architecture, but the multilayer perceptron parameterizes the predictive distribution by simultaneously estimating both the expected value and the log variance ($64\to64\to32\to2$). The model parameters are optimized with BPTT utilizing a Gaussian negative log-likelihood loss function over an extended training schedule of $200$ epochs. A stochastic evaluation with a dropout of $0.05$ across $30$ parallel forward passes allows the network to approximate the predictive distribution.

\end{itemize}

\section{Results}

\subsection{Controlled Forecasting Benchmarks}\label{sec:controlled_results}

\begin{figure}[h!]
    \centering
    \includegraphics[width=\linewidth]{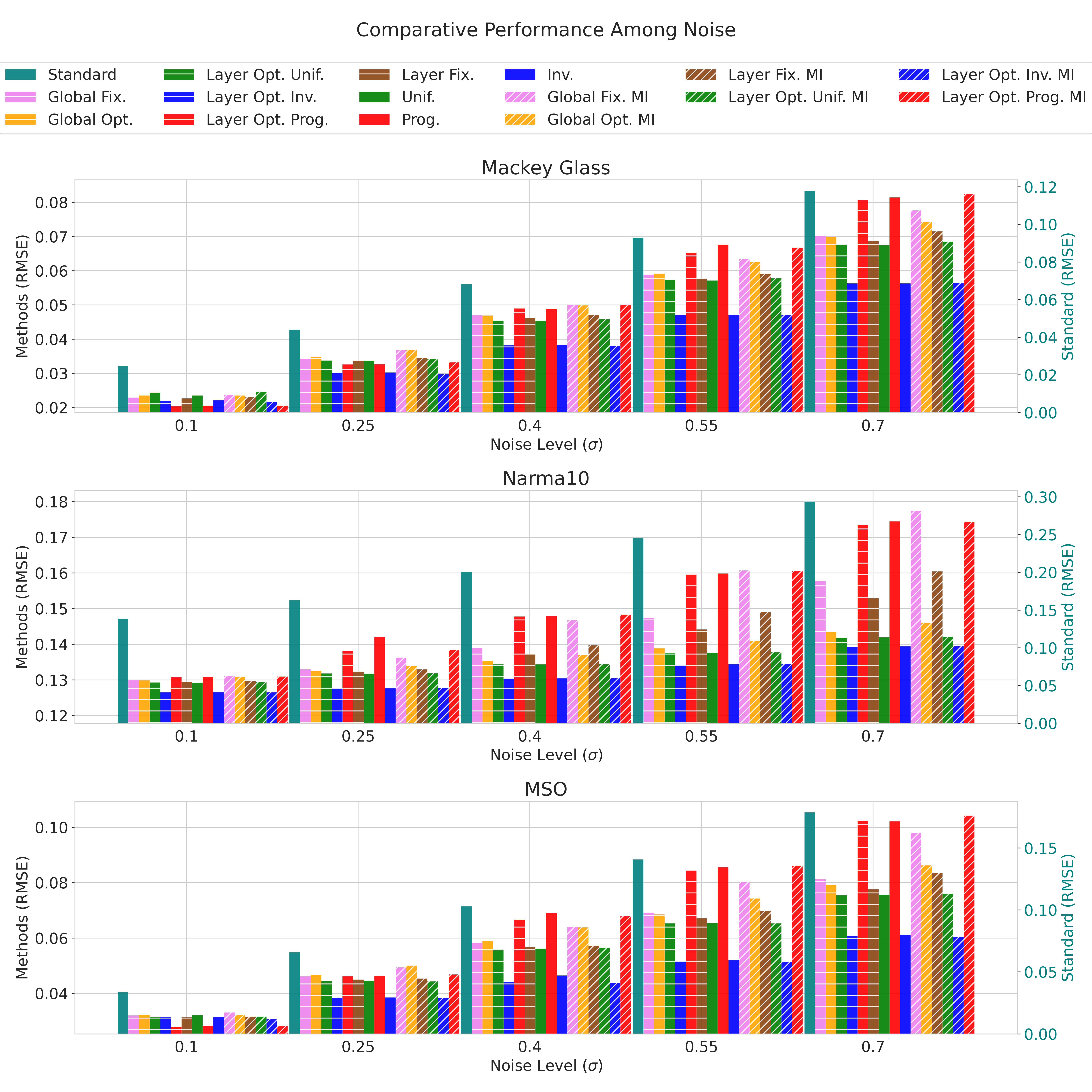}
    \caption{Controlled forecasting benchmarks for the Deep ESN of eight layers. A different scale for the standard Deep ESN was necessary for visualization.}
    \label{fig:systems_RMSE}
\end{figure}

Tables~\ref{tab:mackey_glass},~\ref{tab:narma10}, and~\ref{tab:mso} (see appendix D) report the performance of the methods listed in Tab.~\ref{tab:method_summary} under five noise conditions and three network depths for the Mackey-Glass, Narma10, and MSO tasks, respectively. To summarize, we present the results for eight layers using RMSE bar plots in Fig.~\ref{fig:systems_RMSE}.

In general, we observe that the optimal depth is data dependent. Often, six layers are better than eight or ten layers. For the Mackey-Glass system, deeper representations are beneficial under increased noise levels when dropout techniques are applied, but not when standard regularization is used.

\subsubsection{Does dropout act as an effective regularization method for hierarchically connected reservoirs?}

First, our results show that the standard method performs worse than any other variant in all scenarios and datasets, and this difference increases as noise increases. Therefore, Dropout is an effective and better-suited regularization technique for Deep ESN. We also evaluate the robustness of the proposed variants by measuring the quality of the confidence interval induced by reservoir variability. CI Error results show larger gaps between the standard method and dropout techniques, especially in high-noise regimes and deeper networks. This indicates that dropout reduces uncertainty related to reservoir initialization and produces more calibrated confidence intervals.

\subsubsection{Can depth-dependent retention tendencies properly condition Deep ESNs and mitigate redundancy issues?}

\begin{figure}[h!]
   \centering
    \includegraphics[width=\linewidth]{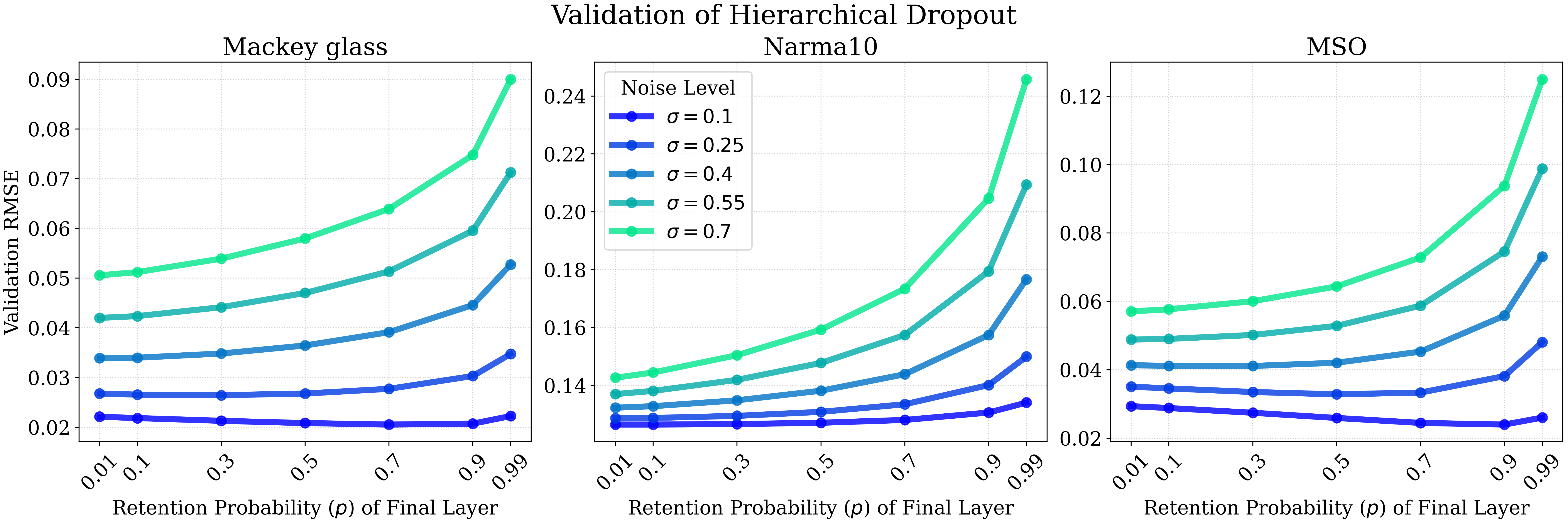}
   \caption{Validation results for the Inv. method for the Deep ESN of eight layers.}
    \label{fig:drop_inv_validation}
\end{figure}

In this research, we explored alternatives beyond conventional dropout with a fixed parameter. Among all variants, we observe that the best variants are those using an inverse retention tendency, which means higher intra-layer retention in early layers and higher intra-layer dropout in deeper layers. Importantly, we describe how the Inv. method achieved these results during validation. We show these validation results in Fig.~\ref{fig:drop_inv_validation}. We observe that the best RMSE was usually achieved with the lowest final retention probability: $p^{(1)}=0.9, \dots, p^{(L)}=0.01$. The advantage of this method is even more pronounced in higher noise scenarios, where generalization is more difficult and additional regularization is required. Conversely, for the lowest noise level $0.1$, we obtained competitive results with higher parameters, indicating the need for high retention probabilities to maintain sufficient capacity to solve the task. This also occurs for both MSO and Mackey-Glass, where Layer Opt. Prog. produces the best performance. However, in both cases, the validated parameter was $0.99$, which indicates high retention that slightly diminishes as depth increases, $p^{(1)}=0.99, \dots, p^{(L)}=0.9$.

This empirical result aligns with previous research showing that Deep ESNs naturally organize temporal representations across multiple levels of abstraction. In particular, their hierarchical structure enables the progressive filtering of external input signals as depth increases \cite{gallicchio2017hierarchical, pinna2025deep}, allowing the network to represent dynamical features at different time-scales and thus capture temporal patterns that exhibit multi–time-scale organization \cite{huang2021functional,sun2022systematic}. At the same time, this hierarchical processing implies that perturbations in the input can persist and propagate through deeper layers \cite{gallicchio2017deep}, making higher layers more sensitive to high-frequency fluctuations and potentially increasing the risk of overfitting.

In light of Prop.~\ref{prop:dropout}, stronger dropout (smaller $p$) in deeper layers translates into a stronger variance-induced diagonal penalty (proportional to $[p(1-p)]^{-1}$) and a reduced contribution of highly correlated deep states in the normal equations, yielding a better-conditioned and more stable closed-form readout in \eqref{eq:closed-form-solution-dropout}, while preserving the most informative directions made available by an increased participation ratio (Prop.~\ref{prop:pr}) and compensating for the degradation of the condition number (Prop.~\ref{prop:cond_monotone}). Therefore, depth-dependent retention tendencies properly condition the Deep ESN and mitigate redundancy issues.

\subsubsection{Does adaptive redundancy-based dropout improve generalization compared with non-adaptive dropout?}

To analyze this research question, we propose four main decisions for using redundancy in Deep ESN. Redundancy can be:  1) Computed intra-layer or inter-layer. 2) Directly applied with a fixed sensitivity or optimized according to a desired density. 3) Calculated to measure linear or non-linear relationships among neurons. 4) Guided by depth-dependent retention tendencies.

First, redundancy can be measured among all neurons of the concatenated reservoir (Global) or within layers (Layer). If we compare Global Fix. with Layer Fix. and Global Opt. with Layer Opt. Unif., in Fig.~\ref{fig:systems_RMSE}, we notice similar or better results for layer variants, particularly in high levels of noise.

Second, we investigated whether optimizing the sparsity profile based on redundancy \eqref{eq:opt-lambda} provides benefits over a fixed mapping. Particularly in high-noise scenarios in Fig.~\ref{fig:systems_RMSE}, we can observe that Global Opt. and Layer Opt. are often similar to or better than Global Fix. and Layer Fix., respectively. 

Third, redundancy can be calculated using the linear Pearson correlation \eqref{eq:linear_map_cov} or with the non-linear adaptation based on Mutual Information \eqref{eq:non-linear-red}. For the Global Fix. and Layer Fix. methods, the non-linear variant performs worse than the linear variant, and the differences become clearer as noise levels increase. The Opt. strategy alleviates these differences, particularly in the case of Global Opt. and Layer Opt. Unif. Meanwhile, Layer Opt. Prog. and Layer Opt. Inv. are often equivalent. The superiority of the linear alternative can be explained from the perspective of the readout. The redundancy that the readout actually experiences, which causes the condition number to deteriorate (Prop.~\ref{prop:cond_monotone}), is linear collinearity. Non-linear dependence measures may capture broader redundancy inherent in the non-linear recurrence, but linear correlation precisely quantifies the specific linear redundancy that degrades the inversion in the closed-form solution.

Fourth, similar to the methods of Prog. and Inv., we design the adaptation of intra-layer redundancy using progressive or inverse tendencies related to network depth. Dropout rates are computed independently for each layer. We solve for layer-specific retention sensitivity parameters based on local redundancy and a desired sparsity defined progressively or inversely with respect to the network depth. This prevents deeper layers from dominating the regularization statistics. Overall, the inverse sparsity strategy consistently yields the lowest errors, confirming that applying stronger dropout to deeper layers is an effective mechanism for generalization resilience under noise. However, the benefit of applying non-linear redundancy is marginal and often not statistically significant compared with the linear one or the redundancy independent alternative. 

\begin{figure}[h!]
   \centering
    \includegraphics[width=\linewidth]{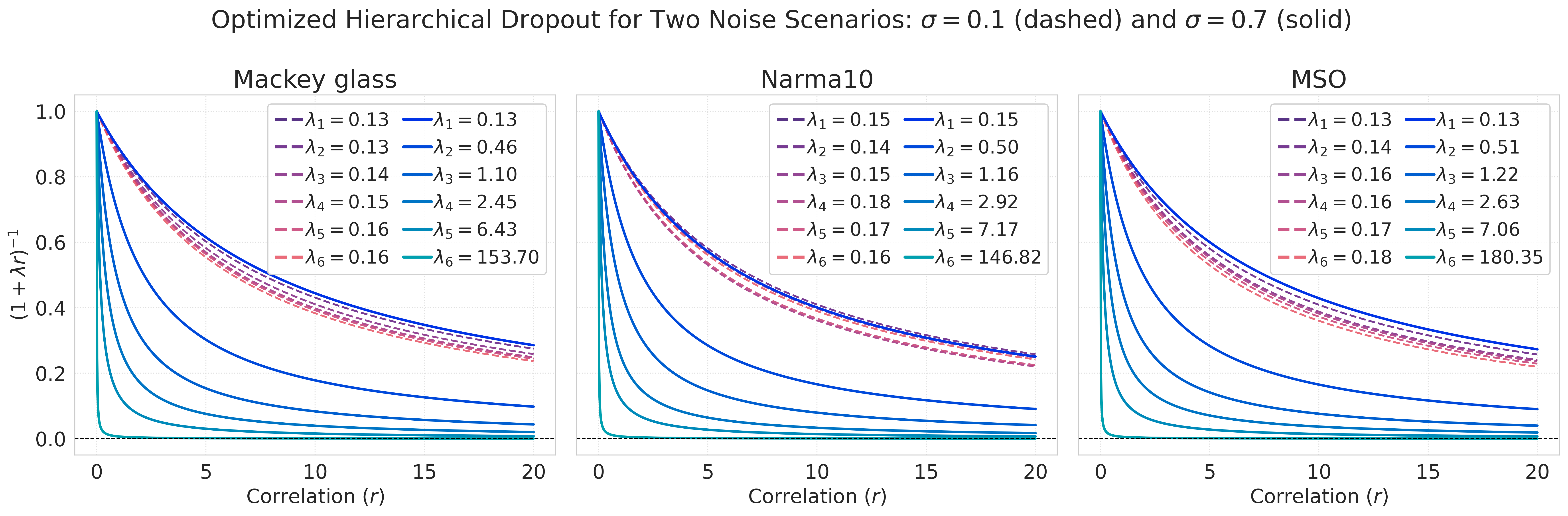}
   \caption{Validation results of the method Layer. Opt. Inv. for the Deep ESN with eight layers. Solid and dashed lines represent the scenario with $\sigma=0.7$ and $\sigma=0.1$, respectively. $\lambda_l$ represents redundancy sensitivity for the layer $l$ computed as the solution of \eqref{eq:opt-lambda}. The function plotted correspond to the hyperbolic mapping defined by each $\lambda_l$ \eqref{eq:hyperbolic_p}. Note that $r$ corresponds to linear redundancy.}
    \label{fig:drop_layer_opt_inv}
\end{figure}

Importantly, we verify the validated protocol for the inverse retention tendency applied to the density-based redundancy sensitivity. Fig.~\ref{fig:drop_layer_opt_inv} presents the dropout function determined by the redundancy sensitivity $\lambda_l$ through layers for each task in two noise scenarios. The redundancy sensitivity was obtained by solving \eqref{eq:opt-lambda} associated with the validation of the desired density hyperparameter $\tau_l$. The final dropout functions follow the same strategy for both noise scenarios. More aggressive dropout is applied to highly correlated values and deeper layers. This effect is especially pronounced in the highest noise level when generalization is more challenging, and thus, deeper layers are more strongly regularized.

Similar to the data-independent dropout methods, in a few low-noise cases, we note Layer Opt. Prog. and Layer Opt. Prog. MI dominate, but this profile effectively collapses toward an inverse-like allocation of high values. In fact, the validated parameter $\tau=0.99$ for the Mackey-Glass and MSO tasks retains almost all neurons, thereby avoiding unnecessary disruption of the dynamics. 

In conclusion, although the best dropout method is usually the increased intra-layer non-linear redundancy penalization guided by a desired density (Layer Opt. Inv. MI), which validates all our components, the principal reduction in error is achieved through the strategy of increasing dropout for deeper layers (Inv.).

\subsection{Industrial Energy Demand Forecasting}\label{sec:industrial_results}

\subsubsection{How does this dropout framework generalize to real-world applications?}

\begin{figure}[h!]
    \centering
    \includegraphics[scale=0.4]{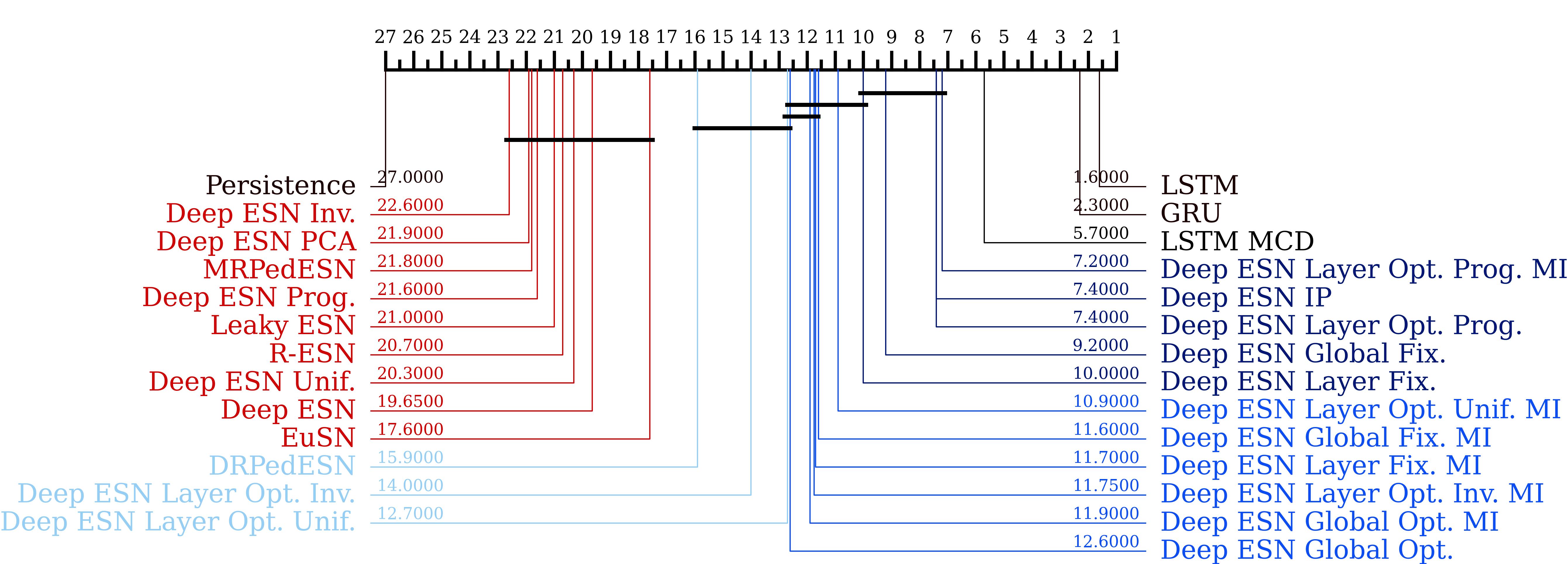}
    \caption{Critical difference diagram for industrial energy demand forecasting tasks. Horizontal bars are based on the Wilcoxon statistical test with 10\% as critical value.}
    \label{fig:CD}
\end{figure}

Tables~\ref{tab:nrmse}, ~\ref{tab:min_rmse}, ~\ref{tab:nmse}, and ~\ref{tab:min_mse} in appendix D present the mean RMSE, the minimum RMSE, the mean MSE, and the minimum MSE, respectively. Tab.~\ref{tab:details_industrial_models} presents the best hyperparameters for all methods. 

The critical difference diagram \cite{demvsar2006statistical} (Fig.~\ref{fig:CD}) summarizes the mean RMSE of all methods evaluated on all datasets and shows the average rank of each method on a number line. Higher-ranked methods (on the right) performed better. Methods connected by a horizontal bar are not significantly different from each other. This analysis mainly identifies six groups of methods with statistical equivalence among datasets. The first group is composed of the gradient-based recurrent neural networks. The second group is composed of four of our proposals, including Deep ESN Dropout and Deep ESN IP, which use gradient-based pretraining of the reservoir. In the third group, we observe that DRPedESN is less accurate than two Deep ESN Dropout variants. This implies that, in real-world scenarios, the supervised pruning of randomized features is less effective than dropping them based on redundancy. The fourth group contains the baseline Deep ESN and ESN variants. Deep ESN is a strong model that improves upon Deep ESN PCA, MRPedESN, Leaky ESN, and R-ESN. Furthermore, Deep ESN only outperforms the three non-adaptive dropout methods that utilize a dropout rate independent of intra- or inter-layer redundancy. This implies that data-dependent dropout rate adaptation is necessary in real-world scenarios. Persistence forms the last group, failing to achieve competitive mean RMSE and MSE results, which indicates that these tasks do not exhibit clear regular patterns. However, Persistence achieved highly competitive minimum RMSE and MSE on F1, S1, and S2, but one of the worst on the remaining datasets, which suggests a diverse set of patterns during the evaluation days. These behaviors in the mean and minimum metrics imply that generalization of non-linear dynamics is required to solve this task. 

Leaky ESN, R-ESN and EuSN are ranked worse than Deep ESNs considering the average of mean RMSE and MSE across datasets, which validates the benefits of stacked reservoirs. Nevertheless, Leaky ESN remains competitive regarding Deep ESN, achieving equal or better MSE values on C1, C2, M1 , P, and S2. This behavior is consistent with an implicit regularization effect induced by leaky integration: when validation favors a smaller leak rate $\alpha$, the state update places more weight on the previous state and effectively drops part of the instantaneous non-linear reservoir activation, see \eqref{eq: esn} and \eqref{eq:cov_descomposition}. From the latter equation of the covariance matrix, we extract a term $\alpha/(2-\alpha)$ that may improve generalization at the cost of reduced reactivity to fluctuations. In practice, the validated $\alpha$ integrators were: $0.8$ for M1, M2, and C2; $0.6$ for P; $1$ for the other six datasets. These high values reinforce the highly non-linear nature of these tasks.

Regarding Deep ESN Dropout variants, we first observe that a naive application of dropout does not guarantee better results, since Deep ESN Unif. ties or loses to Deep ESN in terms of the average across datasets, regarding mean RMSE and MSE, respectively. Furthermore, simple rules such as Inv. or Prog. alone do not improve Deep ESN. Hence, more sophisticated dropout variants are required in real-world problems. A diverse set of proposals performs well in different scenarios. Overall, the best Deep ESN Dropout variants were Deep ESN Layer Opt. Prog. and Deep ESN Layer Opt. Prog. MI for the mean metrics. The best parameter values $p$ for Deep ESN Layer Opt. Prog. were:  $0.999$ for M1, S1, C1, F1, and P; $0.99$ for M3; $0.9$ for M2, S2, C2, and F2. The best parameter values $p$ for Deep ESN Layer Opt. Prog. MI were: $0.999$ for M1, S1, C1, F1, and P; $0.9$ for M2, M3, S2, C2, and F2. Consequently, similar to some low-noise scenarios in the controlled experiments, the best methods adopt decreasing retention as depth increases while maintaining high neuron retention probabilities. The best dropout method (Deep ESN Layer Opt. Prog. MI) improves the mean RMSE by roughly 10.6\% over the baseline Deep ESN (from 20.22 to 18.07). However, its improvement on mean MSE is roughly 15.7\% (from 4.84 to 4.08). Because MSE applies a quadratic penalty to residuals, this larger relative improvement mathematically demonstrates that the redundancy-based dropout is not merely shifting the mean error downward, but actively suppressing large prediction spikes (outliers).

In addition, Fig.~\ref{fig:CD} confirms the superiority of Deep ESN Layer Opt. Prog and its non-linear (MI.) version, although Deep ESN Global Fix. and Deep ESN Layer Fix. statistically match these results with lower rankings. Thus, these results validate defining the dropout rate through the hyperbolic function \eqref{eq:hyperbolic_p} based on linear redundancy measures applied in an inter-layer (Global Fix.) and intra-layer manner (Layer Fix.). For both methods, the validated redundancy sensitivity was $0.3$ for M1 and F2, and $0.1$ for the rest of datasets. Fig.~\ref{fig:drop_layer_opt_inv} shows examples of these functions that resemble a mildly aggressive penalization strategy.

Regarding other alternatives for enhancing Deep ESNs, on the one hand, dimensionality reduction implemented through PCA improves Persistence and ESN variants such as Leaky ESN, EuSN, and R-ESN, but not Deep ESN in terms of the average mean RMSE and MSE among datasets. Therefore, dimensionality reduction is not as beneficial as expected in these scenarios. On the other hand, supervised pruning, based on selecting the most important features or the larger absolute coefficients in linear regression, allows DRPedESN and MRPedESN to outperform both the standard Deep ESN and the standard dropout Deep ESN Unif. in terms of average mean RMSE. Besides, DRPedESN proves to be more robust than MRPedESN, as the latter loses ranking when evaluated on the MSE metric.
Notably, most of the Deep ESN Dropout variants, especially those targeting intra-layer redundancy based on a high desired level of density, achieve a better overall mean and minimum RMSE and MSE than other recent competitive reservoir strategies. Therefore, dropout plays a crucial role in regularizing Deep ESNs in real-world applications. To illustrate its effectiveness, Fig.~\ref{fig:manufacturers_example} shows the accurate predictions produced over four days from the evaluation, where we highlight that for diverse and non-stationary ground truth time series, our proposal adapts beyond simply outputting regular historical patterns, as revealed by the comparison with Persistence predictions.

Finally, iterative optimization methods: Deep ESN IP, LSTM MCD, GRU, and LSTM, in that order achieve the best results for mean RMSE and MSE. The deep learning models are significantly different from Deep ESN IP, which statistically match our proposals. Notably, Deep ESN IP obtains the best minimum RMSE and MSE values. However, this improved accuracy occurs at a cost of scalability, specifically in training time and hardware requirements, as explained in the following subsection.

\subsubsection{Scalability}

Since all our Deep ESNs utilize a closed-form solution for training the readout (Eq.~\ref{eq:closed-form-solution-dropout}), they are categorized as one-shot learning methods in terms of optimization. The dominant computational costs of this closed-form solution arise from the formation of the Gram matrix, requiring $\mathcal{O}(TD^2)$ operations, and its inversion, requiring $\mathcal{O}(D^3)$ operations, where $T$ denotes the number of training temporal samples and $D=L\cdot d_r$ the dimensionality of the final reservoir state representation $C_L$. Consequently, a Deep ESN has the following overall training complexity: $\mathcal{C}_{\mathrm{DESN}}=\mathcal{O}\!\left(TL^2d_r^2 + L^3d_r^3\right)$. 
Regarding the proposed Deep ESN Dropout variants (DESN-D), constructing the diagonal preconditioner matrix $P$ requires $\mathcal{O}(TD)$ operations, while computing the variance regularization term $\Lambda$ requires $\mathcal{O}(D)$. The redundancy-based metrics reuse the already computed Gram matrix and therefore do not modify the asymptotic complexity. The evaluation of \eqref{eq:hyperbolic_p} consists exclusively of element-wise arithmetic operations, resulting in a complexity of $\mathcal{O}(D)$. For the optimized regime (Opt.), determining the target retention density via Brent's method requires $\mathcal{O}(k_BD)$ operations, where $k_B$ denotes the number of iterations of the root-finding procedure \cite{brent1971algorithm}, which is constant with respect to both $T$ and $D$. Therefore, the integration of adaptive dropout preserves the asymptotic training complexity of the original Deep ESN: $\mathcal{C}_{\mathrm{DESN-D}}=\mathcal{C}_{\mathrm{DESN}}$.

In contrast, an equivalent LSTM with the same number of layers $L$ and hidden dimension $D$ iteratively trained for $E$ epochs with BPTT has a computational complexity of: $\mathcal{C}_{\mathrm{LSTM}}=\mathcal{O}\!\left(ETLD^2\right)$ \cite{jaeger2002tutorial}. 

To illustrate the difference, consider the experimental configuration used in this work with $T=336$, $L=9$ or $L=1$, $E=100$, and $d_r=50$ or $d_r=64$. Since the number of epochs required to train an LSTM is naturally larger than the number of layers plus the term $L^2d_r/T$, we have $E=100> L + \frac{L^2d_r}{T} =25$. Multiplying both sides by the common factor $TLd_r^2$ yields $\mathcal{C}_{\mathrm{DESN-D}} < \mathcal{C}_{\mathrm{LSTM}}$, indicating that our Deep ESN Dropout is theoretically more efficient than gradient-based deep recurrent neural networks.

We additionally analyze the scalability of Deep ESN IP. Unlike our Deep ESN Dropout, IP is classified as SGD + one-shot, as it introduces an iterative gradient-based optimization phase prior to the one-shot readout training. However, the optimization rule of IP is entirely local. At each time step, layer, and neuron, only two neuron-specific parameters are updated based solely on the current activation, which does not require gradient propagation through time. Consequently, IP remains independent of sequence length in the optimization dynamics. Additionally, since IP seeks to match a target unimodal Gaussian distribution, convergence occurs in a convex neighborhood around the optimum. As a result, only few epochs are needed, independent of $T$, leading to a computational complexity of: $\mathcal{C}_{\mathrm{IP}}=\mathcal{O}\!\left(TLd_r^2\right)$. Therefore, Deep ESN IP has a complexity of: $\mathcal{C}_{\mathrm{DESN-D}}<\mathcal{C}_{\mathrm{DESN \;IP}}= \mathcal{C}_{\mathrm{DESN}}+\mathcal{C}_{\mathrm{IP}}$.

The practical implications of these complexity differences are confirmed by the empirical training times reported in Tab.~\ref{tab:times}. Compared to non-deep ESNs, Deep ESN introduces minimal training time. Deep ESN Dropout variants, Deep ESN, Deep ESN PCA, and DRPedESN have nearly equivalent training times. Deep ESN IP is more than $21\times$ slower than our proposed Deep ESN Dropout variants on the same CPU hardware. Furthermore, LSTM and LSTM-MCD require GPU acceleration and remain more than $100\times$ and $250\times$ slower than Deep ESN Dropout, respectively. These results demonstrate that adaptive dropout preserves the computational efficiency of one-shot reservoir computing while providing increased representational flexibility at virtually no additional training cost.

\begin{table}[htbp]
\centering
\begin{tabular}{lccc}
\toprule
Method & Training Time (s) & Optimization & Hardware \\
\midrule
LSTM MCD & 51.32 & BPTT & GPU \\
LSTM & 19.90 & BPTT &  GPU \\
GRU & 15.41 & BPTT  & GPU \\
\midrule
Deep ESN IP  & 4.30 & SGD + One-shot & CPU \\
Deep ESN Dropout & [0.20 - 0.23] & One-shot & CPU \\
Deep ESN PCA & 0.20 & One-shot& CPU \\
DRPedESN & 0.16* & One-shot & CPU \\
Deep ESN & 0.20 & One-shot & CPU \\
Leaky ESN & 0.12 & One-shot& CPU \\
EuSN & 0.11 & One-shot & CPU \\
R-ESN & 0.08 & One-shot & CPU \\

\bottomrule
\end{tabular}
\caption{Mean Training Time and Hardware Profile across All Datasets. Experiments were run on a system with an Intel Xeon @ 2.20 GHz CPU (12.7 GB RAM) and an NVIDIA GeForce RTX 3090 GPU (23.69 GB VRAM). Deep ESN variants: Layer Opt. Inv. MI: 0.21, Global Fix.: 0.23, Global Opt.: 0.23, Layer Fix.: 0.21, Layer Opt. Unif.: 0.21, Layer Opt. Prog.: 0.22, Layer Opt. Inv.: 0.22, Unif.: 0.20, Prog.: 0.20,Inv.: 0.20, Global Fix. MI: 0.23, Global Opt. MI: 0.23, Layer Fix. MI: 0.21, Layer Opt. Unif. MI: 0.2, Layer Opt. Prog. MI: 0.21. * has only five layers and pruning is considered as a prior validation phase.
}
\label{tab:times}
\end{table}

\section{Conclusion}\label{sec:conclusion}

This study analyzes Deep ESNs and evaluates the role of dropout as a regularizer, demonstrating that structural management of the reservoirs is essential for generalization. We summarize our conclusions in alignment with our core contributions.

First, we established that dropout acts as an effective and more accurate regularization mechanism than standard ridge regression, which applies an isotropic penalty and fails to discriminate between informative dimensions and redundant collinearities. Instead, dropout acts as both a preconditioner and a regularizer that introduces a variance penalty matrix in the closed-form solution for Deep ESNs.

Second, our analysis of depth-dependent sparsity profiles reveals that
Inv., which aggressively sparsifies deeper layers, amplifies the variance penalty precisely where deep states typically overfit high-frequency noise. Conversely, the Prog. profile, usually characterized by high retention across layers, remains competitive in minimal-noise environments or complex real-world scenarios, where aggressive regularization is less necessary and preserving most capacity of the network is preferred.

Third, while data-dependent dropout guided by redundancy metrics (such as Mutual Information or Pearson correlation) yields slight improvements in generalization, empirical results show that the structural bias of the inverse layer profile provides the vast majority of the regularization benefit against noise.

Fourth, when transitioned to real-world, non-Gaussian noise distributions, several dropout variants outperform standard supervised and unsupervised pruning techniques, such as PCA and linear regression magnitude pruning. This is particularly evident when the dropout rate is defined as an intra-layer function of non-linear redundancy and calibrated for a high level of density.

Future work may consider studying dropout in Deep ESNs with residual connections, other non-linear redundancy measures, other retention rules, and applications to fault diagnosis and missing data.

\section*{Acknowledgements}

Supported by the 'Siemens Energy AI Chair: Energy Sustainability for a Decarbonized Society 5.0' (TSI-100930-2023-5), funded by the Secretary of State for Digitalization and Artificial Intelligence through the ENIA 2022 Chairs call, and co-funded by the European Union-Next Generation EU.

\bibliographystyle{elsarticle-num}
\bibliography{sn-bibliography}

\appendix

\section{Proof I} \label{sec:proof_pr}

 Applying a linearization to the recurrence:
  \begin{equation}
  \begin{split}
    x_t^{(l+1)} &= (1-\alpha)x_{t-1}^{(l+1)} + \alpha \left( W_{inter} x_t^{(l)} + W_{res} x_{t-1}^{(l+1)} \right) \\
    &=\left( (1-\alpha)I + \alpha W_{res} \right) x_{t-1}^{(l+1)} + \alpha W_{inter} x_t^{(l)}
    \end{split}
  \end{equation}
Assuming independence of the cross-terms, the covariance matrix is given by:
  \begin{align}
 {\Sigma}_{l+1} &\approx \mathbb{E}\left[ \left( (1-\alpha){I} + \alpha {W}_{res} \right) {\Sigma}_{l+1} \left( (1-\alpha){I} + \alpha {W}_{res}^T \right) \right] \\
 &+ \alpha^2 \mathbb{E}\left[ {W}_{inter} {\Sigma}_l {W}_{inter}^T \right]
  \end{align}

In the recurrent part, cross terms involving $(1-\alpha)I$ and $\alpha W_{res}$ vanish because $\mathbb{E}[W_{res}] = 0$. Besides, using random matrix theory \cite{bhattacharyya2024applicationrandommatrixtheory}, for a zero-mean random matrix $W_{res}$ and variance ${\sigma_{res}^2}/{d_r} $ and any covariance matrix $\Sigma$, the operation tends toward isotropy in high dimensions:

\begin{equation}
 \mathbb{E}\left[ {W}_{res} {\Sigma}_{l+1} {W}_{res}^T \right] = \frac{\sigma_{res}^2}{d_r} \mathrm{Tr}({\Sigma}_{l+1}) {I} \equiv \gamma_{iso} {I}
\end{equation}

Rearranging to solve for $\Sigma_{l+1}$:
  \begin{align}
      \Sigma_{l+1} &= (1-\alpha)^2 \Sigma_{l+1} + \alpha^2 \gamma_{iso} I + \alpha^2 W_{inter} \Sigma_L W_{inter}^T \\
    \left[ 1 - (1-\alpha)^2 \right] \Sigma_{l} &= \alpha^2 \left( W_{inter} \Sigma_l W_{inter}^T + \gamma_{iso} I \right) \\
    (2\alpha - \alpha^2) \Sigma_{l+1} &= \alpha^2 \left( W_{inter} \Sigma_l W_{inter}^T + \gamma_{iso} I \right) \\
    \Sigma_{l+1} &= \frac{\alpha}{2-\alpha} \left( W_{inter} \Sigma_l W_{inter}^T + \gamma_{iso} I \right)
  \end{align}

Considering $W_{inter}$ initialized with variance $\sigma_W^2$,  we approximate $W_{inter} \approx \sigma_W Q$, where $Q$ is an orthogonal matrix ($Q Q^T = I$).  The matrix $Q \Sigma_l Q^T$ represents a rotation of the basis of $\Sigma_l$, since the eigenvalues are invariant under similarity transformations.

  \begin{equation}
    W_{inter} \Sigma_l W_{inter}^T \approx \sigma_W^2 Q \Sigma_l Q^T
  \end{equation}

Therefore, the covariance $\Sigma_{l+1}$ is diagonalizable:

\begin{equation} \label{eq:cov_descomposition}
    \Sigma_{l+1} = \underbrace{\frac{\alpha \sigma_W^2}{2-\alpha}}_{C} Q \Sigma_l Q^T + \underbrace{\frac{\alpha \gamma_{iso}}{2-\alpha}}_{K} I
\end{equation}

This implies that the eigenvalues $\lambda_i^{(l+1)}$ of $\Sigma_{l+1}$ are affine transformations of the eigenvalues $\lambda_i^{(l)}$ of $\Sigma_l$:

\begin{equation}\label{eq:linear_map_cov}
    \lambda_i^{(l+1)} = C \lambda_i^{(l)} + K, \quad \text{where } C, K > 0
  \end{equation}

Subsequently, the participation ratio for layer $l+1$ is:
\begin{equation}
    S(\Sigma_{l+1}) =\frac{(\sum_i (C \lambda_i^{(l)} + K))^2}{\sum_i (C \lambda_i^{(l)} + K)^2}
\end{equation}

Since $S$ is scale-invariant ($S(c{v}) = S({v})$), we can divide by $C$:

\begin{equation}
    S(\Sigma_{l+1}) = \frac{(\sum_i (\lambda_i^{(l)} + \epsilon))^2}{\sum_i (\lambda_i^{(l)} + \epsilon)^2},
  \end{equation}
where $\epsilon = K/C > 0$. Let $T = \sum _i\lambda^{(l)}_i$ and $Q = \sum_i (\lambda^{(l)}_i)^2$. Let's see why the following inequality holds: 
  \begin{equation}
     S(\Sigma_{l+1})=\frac{(T + d_r\epsilon)^2}{Q + 2\epsilon T + d_r\epsilon^2} > \frac{T^2}{Q} =  S(\Sigma_{l})
  \end{equation}
Cross-multiplying (since the denominators are positive):
  \begin{align}
    Q T^2 + 2Td_rQ\epsilon + Q {d_r}^2\epsilon^2 &> Q T^2 + 2 T^3 \epsilon + T^2 d_r \epsilon^2 \\
    2Td_rQ + Q {d_r}^2\epsilon &> 2 T^3 + T^2 d_r \epsilon \\
    (2T + \epsilon d_r)(d_rQ - T^2) &> 0
  \end{align}
  The first term $(2T + \epsilon d_r)$ is strictly positive since the eigenvalues of a covariance matrix are always non-negative $\lambda^{(l)} \ge 0$ and $\epsilon > 0$. The second term depends on the Cauchy-Schwarz inequality: $(\sum \lambda^{(l)}_i)^2 \le d_r \sum (\lambda^{(l)}_i)^2$, which is equivalent to $T^2 \le d_rQ$. 
  The inequality is strict ($d_rQ > T^2$) if and only if the eigenvalues are not all equal, trivial for Deep ESNs as the input is typically low-rank (non-white), ensuring variance in $\lambda^{(l)}_i$. Therefore, we have proven that the participation ratio increases with depth.

As a consequence, we analyze the variance of the eigenvalues of the covariance matrix. The coefficient of variation squared for the eigenvalues at layer $l$ is defined as:
  \begin{equation}
    \text{CV}(\Sigma_l)^2 = \frac{\mathrm{Var}(\lambda^{(l)})}{\overline{\lambda^{(l)}}^2} = \frac{\frac{1}{d_r}\sum_{i=1}^{d_r} (\lambda^{(l)}_i - \overline{\lambda^{(l)}} )^2}{\overline{\lambda^{(l)}}^2}
  \end{equation}
  
  Given the affine relationship in  \eqref{eq:linear_map_cov}, the mean and the variance of the eigenvalues at layer $l+1$ transform as follows:
  \begin{equation}
    \overline{\lambda^{(l+1)}} = C\overline{\lambda^{(l)}} + K \; ; \; \mathrm{Var}(\lambda^{(l+1)}) = C^2 \mathrm{Var}(\lambda^{(l)}).
  \end{equation}
As the covariance matrices are positive semi-definite, $\overline{\lambda} > 0$. It strictly follows that:
  \begin{equation}
    \text{CV}(\Sigma_{l+1})^2 = \frac{C^2 \mathrm{Var}(\lambda^{(l)})}{(C\overline{\lambda^{(l)}} + K)^2} < \frac{C^2 \mathrm{Var}(\lambda^{(l)})}{(C \overline{\lambda^{(l)}})^2}  = \text{CV}(\Sigma_l)^2.
  \end{equation}
  
 The constant injection of isotropic noise $K$ guarantees that the relative dispersion of the eigenspectrum strictly contracts, forcing the state space toward a more uniform distribution.

Finally, we characterize the limit behavior and the spectral rate of convergence. \eqref{eq:linear_map_cov} can be rewritten in terms of the eigenvalue $\lambda_i^{(l)}$ at layer $l$ and the initial eigenvalue $\lambda_i^{(0)}$:
  \begin{equation}
    \lambda_i^{(l)} = C^l \lambda_i^{(0)} + K \left( \frac{1-C^l}{1-C} \right)
  \end{equation}
  
We analyze the asymptotic behavior in two regimes. First, for a stable regime ($C < 1$): the memory of the initial condition $\lambda_i^{(0)}$ vanishes, since $\lim_{l \to \infty} \lambda_i^{(l)} =K/(1-C)=\lambda^*$ for all $i=1 \dots d_r$. Second, for a chaotic regime ($C \ge 1$), we study the ratio between any two eigenvalues: $
        \lim_{l \to \infty} {\lambda_i^{(l)}}/{\lambda_j^{(l)}} = [ { \lambda_i^{(0)} + K/(C-1)}] / [{\lambda_j^{(0)} + K/(C-1)}]=\lambda^*$. In both cases, regardless of $i$, the spectrum becomes isotropic at $\lambda^*$, where $\lambda^*$ denotes the limiting value. Thus, we calculate the limit of the participation ratio:
\begin{equation}
    \lim_{l \to \infty} S(\Sigma_l) = \frac{(\sum \lambda^*)^2}{\sum (\lambda^*)^2} = \frac{(d_r \lambda^*)^2}{d_r (\lambda^*)^2} = d_r.
  \end{equation}

  \qed

\section{Proof II} \label{sec:proof_cond_monotone} 
Consider the following characterization of the extreme singular values:
\begin{equation}
    \sigma_{\max}({M}) = \max_{\|{z}\|_2=1}\|{M}{z}\|_2,
    \qquad
    \sigma_{\min}({M}) = \min_{\|{z}\|_2=1}\|{M}{z}\|_2.
  \end{equation}
  Recall ${C}_{l+1}=[C_l \mid {X}_{l+1}\,]$ and let any ${u}\in\mathbb{R}^{l\cdot d_r}$ such that $\|{u}\|_2=1$. Let ${z} = [\,{u}^T\ {0}^T\,]^T$, which satisfies $\|{z}\|_2=1$. Then
  \begin{equation}
    \|{C}_{l+1}{z}\|_2 = \|{C}_l{u} + {X}_{l+1}{0}\|_2 = \|{C}_l{u}\|_2.
  \end{equation}
  Since the max over the full unit sphere is at least the max over the restricted subset $\{\,[{u};{0}] : \|{u}\|_2=1\,\}$, we have $\sigma_{\max}({C}_{l+1}) \ge \sigma_{\max}({C}_l)$. Equivalently, the min over the full unit sphere is at most the min over any subset, hence $\sigma_{\min}({C}_{l+1}) \le \sigma_{\min}({C}_l)$. Combining both inequalities yields:
  \begin{equation}
    \kappa({C}_{l+1})=\frac{\sigma_{\max}({C}_{l+1})}{\sigma_{\min}({C}_{l+1})}
    \ge
    \frac{\sigma_{\max}({C}_l)}{\sigma_{\min}({C}_l)}
    =\kappa({C}_l).
  \end{equation}
    \qed

\section{Proof III} \label{sec:proof_dropout} 

Observe that $\mathbb{E}[Z^2] = (\mathbb{E}[Z])^2 + \text{Var}(Z)$ applies to the expected squared error:
  \begin{align}
    \mathbb{E}_{{R}} [ \| {Y} - ({C_L} \circ {R}) {W} \|_2^2 ] &= \| {Y} - \mathbb{E}_{{R}}[{C_L} \circ {R}]{W} \|_2^2 + \text{Var}_{{R}} \left[ ({C_L} \circ {R}){W} \right]
  \end{align}

Since $\mathbb{E}[R_{ij}] = p_j$, we have $\mathbb{E}[{C_L} \circ {R}] = {C_L}{P}$, where $P$ is the diagonal matrix associated with the set of $p_j$. Moreover, the term $({C_L} \circ {R}){W}$ can be written as $\sum_{j=1}^D w_j ({x}_j \circ {r}_j)$. Therefore, since the variance is $\text{Var}(R_{ij}) = p_j(1 - p_j)$, then:

\begin{align}
        \text{Var} \left[ \sum_{j=1}^D w_j ({x}_j \circ {r}_j) \right]& = \sum_{j=1}^D w_j^2 \sum_{i=1}^T x_{ij}^2 \text{Var}(R_{ij}) \\
     &= \sum_{j=1}^D w_j^2 \left( \sum_{i=1}^T x_{ij}^2 \right) p_j(1 - p_j) \\
    &= \sum_{j=1}^D w_j^2 \|{x}_j\|_2^2 \, p_j(1 - p_j) \\
    &= {W}^T {\Lambda} {W}
  \end{align}
  where ${\Lambda}$ is the diagonal matrix with entries $\Lambda_{jj} = \|{x}_j\|_2^2 p_j(1-p_j)$.

Substituting the terms back into the original objective, we obtain the deterministic form:
\begin{equation}
    \mathcal{J}_{det}({W}) = \| {Y} - {C_L}{P}{W} \|_2^2 + {W}^T {\Lambda} {W} + \lambda_{ridge} \|{W}\|_2^2
  \end{equation}

To find the global minimum, we compute the gradient:

\begin{align}
    \nabla_{{W}} \mathcal{J}_{det} &= \nabla_{{W}} \left( - 2{Y}^T {C_L}{P}{W} + {W}^T {P}{C_L}^T {C_L}{P}{W} + {W}^T ({\Lambda} + \lambda_{ridge}{I}) {W} \right) \\
    &= -2{P}{C_L}^T {Y} + 2{P}{C_L}^T {C_L}{P}{W} + 2({\Lambda} + \lambda_{ridge}{I}){W},
  \end{align}
  setting $\nabla_{{w}} \mathcal{J}_{det} = {0}$ yields the normal equations:
  \begin{align}
    {P}{C_L}^T {C_L}{P}{W} + ({\Lambda} + \lambda_{ridge}{I}){W} &= {P}{C_L}^T {Y} \\
    \left( {P}{C_L}^T {C_L}{P} + {\Lambda} + \lambda_{ridge}{I} \right) {W}^* &= {P}{C_L}^T {Y}
  \end{align}

\qed

\section{Tables and figures}

\begin{figure}[h!]
    \centering
    \hspace*{-3cm}\includegraphics[scale=0.32]{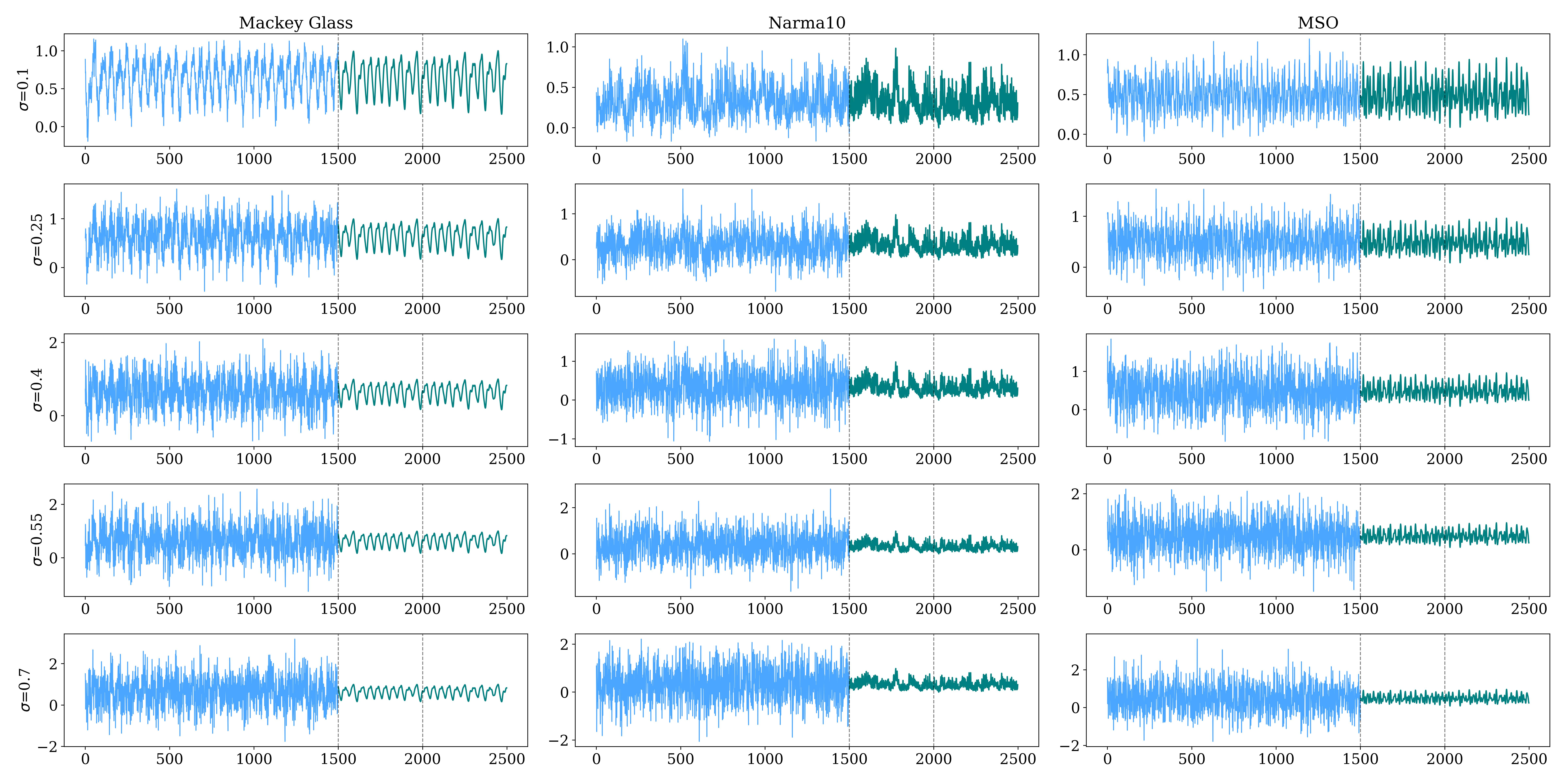}
    \caption{Controlled forecasting benchmarks. Vertical lines denote the separation between the validation and test sets.}
    \label{fig:systems}
\end{figure}

\begin{figure}[h!]
 \centering
    \vspace*{-3cm}\hspace*{-2cm}\includegraphics[scale=0.35]{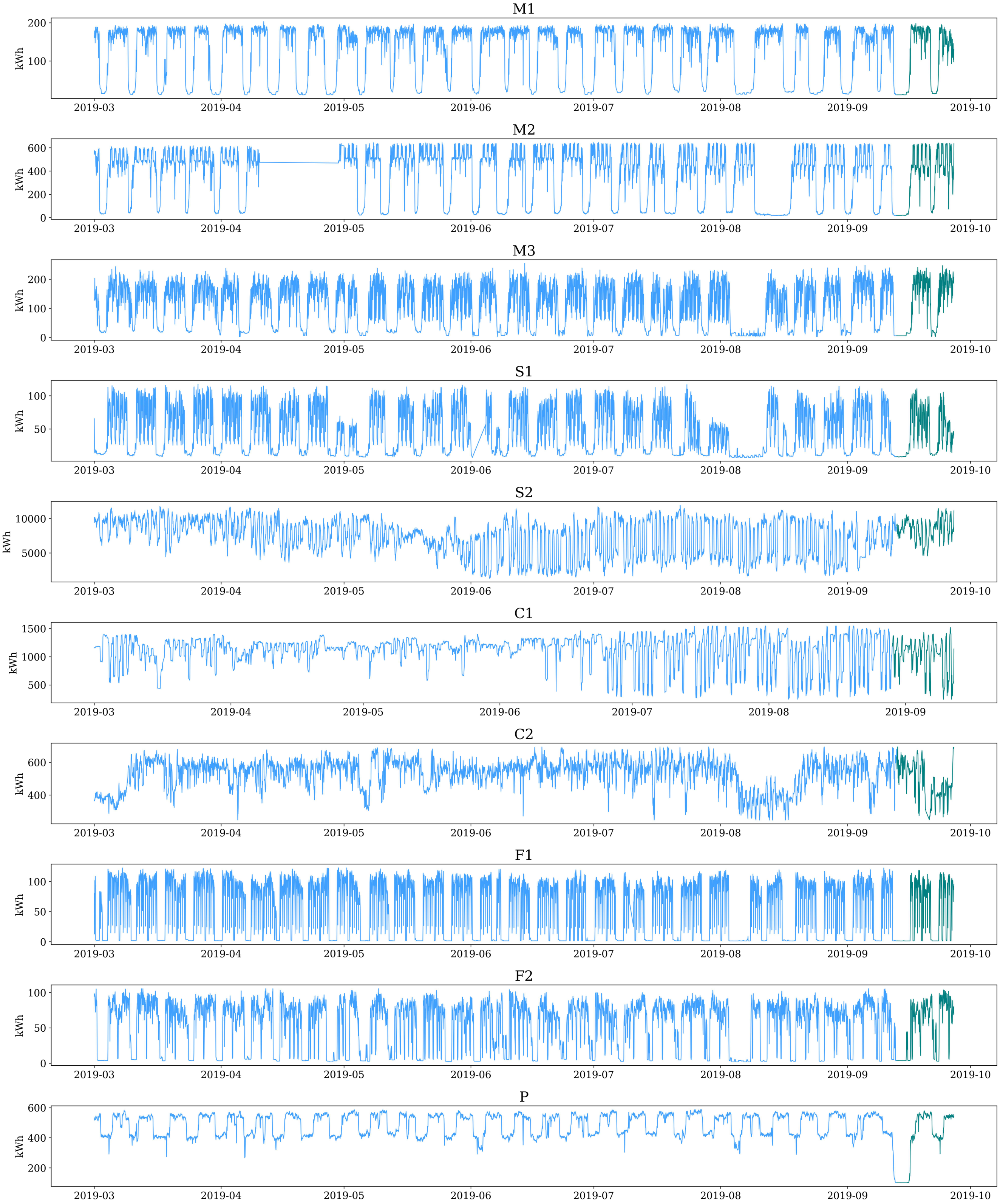}
    \caption{Industrial Energy Demand Forecasting. The final segment of the signal, shown in a different color, represents the test set.}
    \label{fig:manufacturers}
\end{figure}

\begin{figure}[h!]
 \centering
 \hspace*{-2cm}
    \includegraphics[scale=0.35]{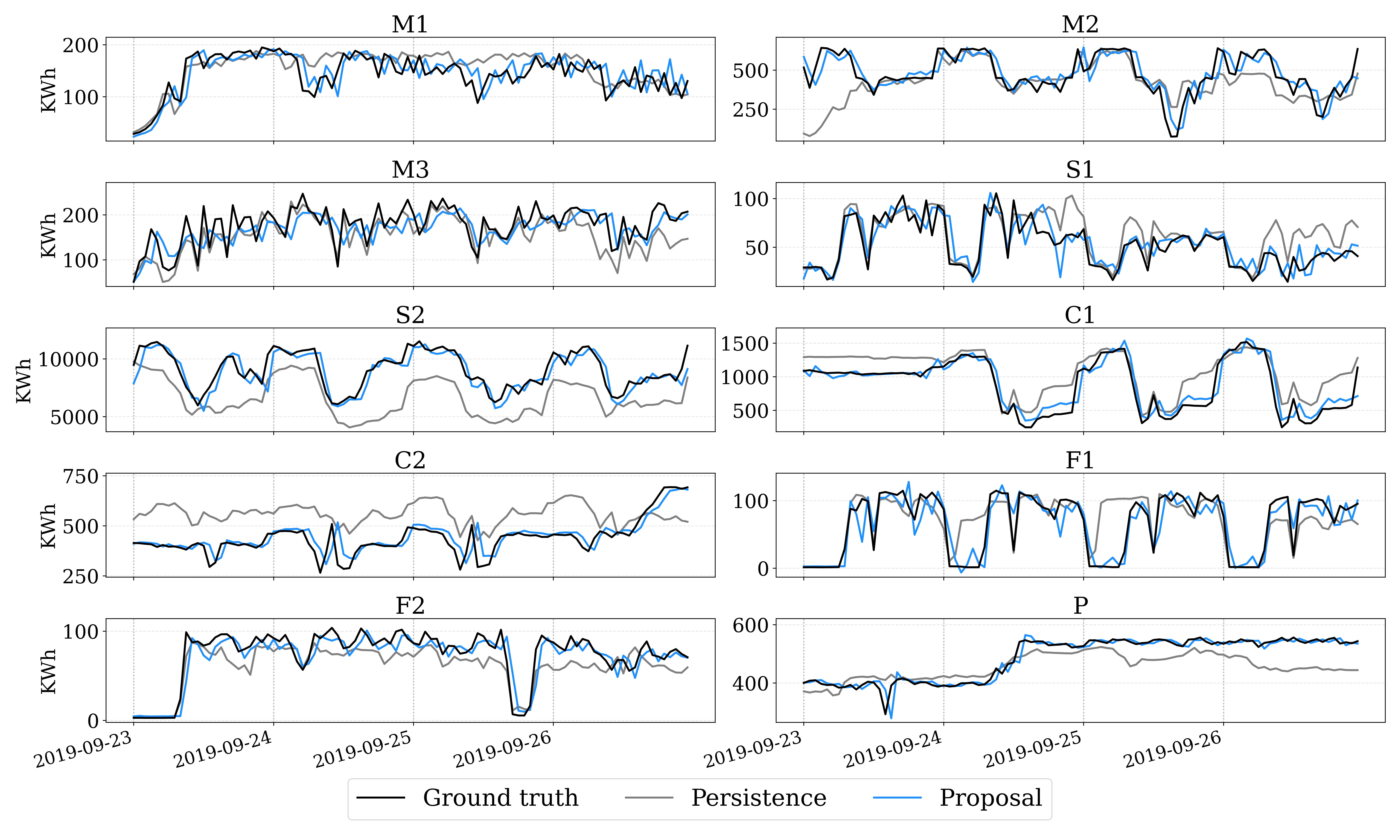}
    \caption{Example of industrial energy demand forecasting during four evaluation days (vertical lines). The proposed method corresponds to Deep ESN Layer Opt. Prog. MI.}
    \label{fig:manufacturers_example}
\end{figure}

\begin{table}[ht]
\centering
\resizebox{10 cm}{!}{
\begin{tabular}{l l | l l l | l l l | l l l}
\toprule
\multirow{2}{*}{\textbf{Noise}} & \multirow{2}{*}{\textbf{Method}} & \multicolumn{3}{c|}{\textbf{Layers = 6}} & \multicolumn{3}{c|}{\textbf{Layers = 8}} & \multicolumn{3}{c}{\textbf{Layers = 10}} \\
& & \textbf{RMSE} & \textbf{NRMSE} & \textbf{CI Error} & \textbf{RMSE} & \textbf{NRMSE} & \textbf{CI Error} & \textbf{RMSE} & \textbf{NRMSE} & \textbf{CI Error} \\
\midrule
\multirow{16}{*}{0.1}
 & Standard & 0.018 * & 0.028 * & 0.037 & 0.025 * & 0.038 * & 0.054 & 0.027 * & 0.042 * & 0.065 \\
 & Unif. & 0.018 * & 0.028 * & 0.036 & 0.024 * & 0.037 * & 0.051 & 0.023 * & 0.035 * & 0.052 \\
 & Prog. & 0.020 * & 0.030 * & 0.040 & 0.021 * & \textbf{0.032} & 0.042 & \textbf{0.021} & \textbf{0.032} & 0.046 \\
 & Inv. & 0.020 * & 0.030 * & 0.040 & 0.022 * & 0.034 * & 0.044 & 0.022 * & 0.034 * & 0.045 \\
 & Global Fix. & 0.019 * & 0.029 * & 0.039 & 0.023 * & 0.036 * & 0.050 & 0.024 * & 0.037 * & 0.056 \\
 & Global Opt. & 0.018 * & 0.028 * & 0.036 & 0.024 * & 0.037 * & 0.051 & 0.024 * & 0.037 * & 0.056 \\
 & Layer Opt. Unif. & 0.018 * & 0.028 * & 0.037 & 0.025 * & 0.038 * & 0.054 & 0.023 * & 0.035 * & 0.052 \\
 & Layer Opt. Inv. & 0.019 * & 0.030 * & 0.040 & 0.022 * & 0.034 * & 0.044 & 0.022 & 0.033 & 0.045 \\
 & Layer Opt. Prog. & \textbf{0.016} & \textbf{0.026} & 0.031 & \textbf{0.020} & \textbf{0.032} & \textbf{0.041} & \textbf{0.021} & \textbf{0.032} & 0.046 \\
 & Layer Fix. & 0.019 * & 0.029 * & 0.039 & 0.023 * & 0.035 * & 0.049 & 0.023 * & 0.036 * & 0.054 \\
 & Global Fix. MI & 0.019 * & 0.029 * & 0.037 & 0.024 * & 0.037 * & 0.053 & 0.025 * & 0.039 * & 0.060 \\
 & Global Opt. MI & 0.018 * & 0.027 * & 0.033 & 0.024 * & 0.037 * & 0.051 & 0.025 * & 0.039 * & 0.060 \\
 & Layer Fix. MI & 0.019 * & 0.029 * & 0.036 & 0.023 * & 0.036 * & 0.050 & 0.024 * & 0.037 * & 0.056 \\
 & Layer Opt. Unif. MI & 0.018 * & 0.027 * & 0.033 & 0.025 * & 0.038 * & 0.054 & 0.023 * & 0.035 * & 0.053 \\
 & Layer Opt. Inv. MI & 0.020 * & 0.032 * & 0.042 & 0.022 * & 0.034 * & 0.044 & \textbf{0.021} & 0.033 & \textbf{0.042} \\
 & Layer Opt. Prog. MI & 0.017 * & \textbf{0.026} & \textbf{0.030} & 0.021 * & \textbf{0.032} & 0.042 & \textbf{0.021} & \textbf{0.032} & 0.047 \\
\midrule
\multirow{16}{*}{0.25}
 & Standard & 0.041 * & 0.064 * & 0.081 & 0.044 * & 0.068 * & 0.100 & 0.054 * & 0.084 * & 0.145 \\
 & Unif. & 0.033 * & 0.052 * & 0.067 & 0.034 * & 0.052 * & 0.069 & 0.029 * & 0.046 * & 0.075 \\
 & Prog. & 0.033 * & 0.052 * & 0.067 & 0.033 * & 0.051 * & 0.066 & 0.034 * & 0.053 * & 0.087 \\
 & Inv. & 0.028 * & 0.043 * & 0.044 & \textbf{0.030} & 0.047 * & 0.048 & \textbf{0.021} & 0.033 * & 0.040 \\
 & Global Fix. & 0.033 * & 0.052 * & 0.069 & 0.034 * & 0.053 * & 0.070 & 0.031 * & 0.049 * & 0.082 \\
 & Global Opt. & 0.034 * & 0.053 * & 0.069 & 0.035 * & 0.054 * & 0.074 & 0.031 * & 0.049 * & 0.082 \\
 & Layer Opt. Unif. & 0.033 * & 0.051 * & 0.067 & 0.034 * & 0.052 * & 0.070 & 0.029 * & 0.046 * & 0.075 \\
 & Layer Opt. Inv. & 0.027 * & 0.042 * & 0.043 & \textbf{0.030} & 0.047 * & 0.048 & \textbf{0.021} & 0.033 * & 0.040 \\
 & Layer Opt. Prog. & 0.032 * & 0.050 * & 0.062 & 0.033 * & 0.051 * & 0.066 & 0.034 * & 0.053 * & 0.087 \\
 & Layer Fix. & 0.033 * & 0.051 * & 0.067 & 0.034 * & 0.052 * & 0.068 & 0.030 * & 0.047 * & 0.079 \\
 & Global Fix. MI & 0.035 * & 0.054 * & 0.074 & 0.037 * & 0.057 * & 0.081 & 0.035 * & 0.054 * & 0.095 \\
 & Global Opt. MI & 0.035 * & 0.055 * & 0.073 & 0.037 * & 0.057 * & 0.081 & 0.035 * & 0.054 * & 0.095 \\
 & Layer Fix. MI & 0.033 * & 0.052 * & 0.069 & 0.035 * & 0.054 * & 0.073 & 0.031 * & 0.048 * & 0.082 \\
 & Layer Opt. Unif. MI & 0.033 * & 0.051 * & 0.066 & 0.034 * & 0.053 * & 0.072 & 0.030 * & 0.046 * & 0.076 \\
 & Layer Opt. Inv. MI & \textbf{0.026} & \textbf{0.041} & \textbf{0.041} & \textbf{0.030} & \textbf{0.046} & \textbf{0.045} & \textbf{0.021} & \textbf{0.032} & \textbf{0.039} \\
 & Layer Opt. Prog. MI & 0.032 * & 0.050 * & 0.063 & 0.033 * & 0.052 * & 0.069 & 0.035 * & 0.055 * & 0.090 \\
\midrule
\multirow{16}{*}{0.4}
 & Standard & 0.064 * & 0.099 * & 0.124 & 0.068 * & 0.106 * & 0.156 & 0.086 * & 0.133 * & 0.229 \\
 & Unif. & 0.043 * & 0.067 * & 0.086 & 0.045 * & 0.071 * & 0.083 & 0.036 * & 0.056 * & 0.089 \\
 & Prog. & 0.052 * & 0.081 * & 0.112 & 0.049 * & 0.076 * & 0.100 & 0.052 * & 0.081 * & 0.133 \\
 & Inv. & 0.032 * & 0.050 * & 0.050 & \textbf{0.038} & 0.060 & \textbf{0.054} & \textbf{0.025} & \textbf{0.038} & \textbf{0.045} \\
 & Global Fix. & 0.044 * & 0.068 * & 0.090 & 0.047 * & 0.073 * & 0.090 & 0.039 * & 0.060 * & 0.101 \\
 & Global Opt. & 0.045 * & 0.070 * & 0.090 & 0.047 * & 0.073 * & 0.091 & 0.038 * & 0.060 * & 0.099 \\
 & Layer Opt. Unif. & 0.043 * & 0.067 * & 0.085 & 0.045 * & 0.071 * & 0.084 & 0.036 * & 0.056 * & 0.090 \\
 & Layer Opt. Inv. & 0.032 * & 0.049 * & 0.049 & \textbf{0.038} & \textbf{0.059} & \textbf{0.054} & \textbf{0.025} & \textbf{0.038} & \textbf{0.045} \\
 & Layer Opt. Prog. & 0.048 * & 0.074 * & 0.095 & 0.049 * & 0.076 * & 0.100 & 0.050 * & 0.077 * & 0.134 \\
 & Layer Fix. & 0.043 * & 0.067 * & 0.087 & 0.046 * & 0.072 * & 0.086 & 0.037 * & 0.058 * & 0.096 \\
 & Global Fix. MI & 0.046 * & 0.072 * & 0.099 & 0.050 * & 0.078 * & 0.104 & 0.048 * & 0.074 * & 0.130 \\
 & Global Opt. MI & 0.046 * & 0.072 * & 0.098 & 0.050 * & 0.078 * & 0.103 & 0.043 * & 0.067 * & 0.116 \\
 & Layer Fix. MI & 0.043 * & 0.067 * & 0.090 & 0.047 * & 0.073 * & 0.092 & 0.040 * & 0.062 * & 0.104 \\
 & Layer Opt. Unif. MI & 0.042 * & 0.066 * & 0.084 & 0.046 * & 0.071 * & 0.087 & 0.036 * & 0.056 * & 0.091 \\
 & Layer Opt. Inv. MI & \textbf{0.031} & \textbf{0.048} & \textbf{0.048} & \textbf{0.038} & \textbf{0.059} & \textbf{0.054} & \textbf{0.025} & 0.039 & 0.046 \\
 & Layer Opt. Prog. MI & 0.048 * & 0.075 * & 0.097 & 0.050 * & 0.078 * & 0.104 & 0.051 * & 0.079 * & 0.138 \\
\midrule
\multirow{16}{*}{0.55}
 & Standard & 0.087 * & 0.135 * & 0.168 & 0.093 * & 0.145 * & 0.212 & 0.117 * & 0.182 * & 0.313 \\
 & Unif. & 0.051 * & 0.080 * & 0.100 & 0.057 * & 0.089 * & 0.097 & 0.042 * & 0.066 * & 0.105 \\
 & Prog. & 0.065 * & 0.101 * & 0.137 & 0.068 * & 0.105 * & 0.142 & 0.064 * & 0.099 * & 0.178 \\
 & Inv. & 0.038 * & 0.058 * & 0.058 & \textbf{0.047} & \textbf{0.073} & \textbf{0.065} & \textbf{0.030} & \textbf{0.046} & \textbf{0.052} \\
 & Global Fix. & 0.052 * & 0.081 * & 0.106 & 0.059 * & 0.091 * & 0.108 & 0.047 * & 0.073 * & 0.123 \\
 & Global Opt. & 0.052 * & 0.081 * & 0.105 & 0.059 * & 0.092 * & 0.105 & 0.046 * & 0.071 * & 0.118 \\
 & Layer Opt. Unif. & 0.050 * & 0.078 * & 0.099 & 0.057 * & 0.089 * & 0.098 & 0.043 * & 0.066 * & 0.106 \\
 & Layer Opt. Inv. & 0.037 * & 0.057 * & 0.057 & \textbf{0.047} & \textbf{0.073} & \textbf{0.065} & \textbf{0.030} & \textbf{0.046} & 0.053 \\
 & Layer Opt. Prog. & 0.063 * & 0.097 * & 0.129 & 0.065 * & 0.102 * & 0.135 & 0.064 * & 0.100 * & 0.177 \\
 & Layer Fix. & 0.051 * & 0.080 * & 0.102 & 0.058 * & 0.090 * & 0.102 & 0.044 * & 0.069 * & 0.113 \\
 & Global Fix. MI & 0.058 * & 0.089 * & 0.123 & 0.064 * & 0.099 * & 0.130 & 0.062 * & 0.096 * & 0.168 \\
 & Global Opt. MI & 0.055 * & 0.086 * & 0.117 & 0.063 * & 0.097 * & 0.119 & 0.050 * & 0.078 * & 0.127 \\
 & Layer Fix. MI & 0.053 * & 0.082 * & 0.109 & 0.059 * & 0.092 * & 0.111 & 0.050 * & 0.078 * & 0.131 \\
 & Layer Opt. Unif. MI & 0.050 * & 0.077 * & 0.099 & 0.058 * & 0.090 * & 0.100 & 0.043 * & 0.066 * & 0.101 \\
 & Layer Opt. Inv. MI & \textbf{0.036} & \textbf{0.056} & \textbf{0.056} & \textbf{0.047} & \textbf{0.073} & \textbf{0.065} & \textbf{0.030} & 0.047 * & 0.054 \\
 & Layer Opt. Prog. MI & 0.063 * & 0.098 * & 0.131 & 0.067 * & 0.104 * & 0.140 & 0.066 * & 0.103 * & 0.183 \\
\midrule
\multirow{16}{*}{0.7}
 & Standard & 0.110 * & 0.170 * & 0.213 & 0.118 * & 0.183 * & 0.268 & 0.149 * & 0.232 * & 0.398 \\
 & Unif. & 0.059 * & 0.091 * & 0.111 & 0.067 * & 0.105 * & 0.113 & 0.045 * & 0.070 * & 0.108 \\
 & Prog. & 0.078 * & 0.122 * & 0.165 & 0.081 * & 0.127 * & 0.170 & 0.078 * & 0.121 * & 0.217 \\
 & Inv. & 0.043 * & 0.067 * & 0.067 & \textbf{0.056} & \textbf{0.088} & \textbf{0.076} & \textbf{0.035} & \textbf{0.055} & \textbf{0.061} \\
 & Global Fix. & 0.061 * & 0.095 * & 0.123 & 0.070 * & 0.109 * & 0.126 & 0.057 * & 0.088 * & 0.146 \\
 & Global Opt. & 0.060 * & 0.093 * & 0.115 & 0.070 * & 0.109 * & 0.123 & 0.049 * & 0.076 * & 0.120 \\
 & Layer Opt. Unif. & 0.058 * & 0.090 * & 0.109 & 0.068 * & 0.105 * & 0.114 & 0.046 * & 0.071 * & 0.109 \\
 & Layer Opt. Inv. & 0.043 * & 0.066 * & 0.066 & \textbf{0.056} & \textbf{0.088} & \textbf{0.076} & 0.036 & \textbf{0.055} & \textbf{0.061} \\
 & Layer Opt. Prog. & 0.077 * & 0.120 * & 0.161 & 0.081 * & 0.125 * & 0.167 & 0.079 * & 0.122 * & 0.219 \\
 & Layer Fix. & 0.059 * & 0.092 * & 0.118 & 0.069 * & 0.107 * & 0.119 & 0.053 * & 0.082 * & 0.133 \\
 & Global Fix. MI & 0.070 * & 0.108 * & 0.149 & 0.078 * & 0.121 * & 0.159 & 0.077 * & 0.119 * & 0.208 \\
 & Global Opt. MI & 0.065 * & 0.101 * & 0.137 & 0.074 * & 0.116 * & 0.141 & 0.055 * & 0.086 * & 0.142 \\
 & Layer Fix. MI & 0.063 * & 0.098 * & 0.130 & 0.072 * & 0.111 * & 0.134 & 0.061 * & 0.096 * & 0.159 \\
 & Layer Opt. Unif. MI & 0.058 * & 0.089 * & 0.107 & 0.069 * & 0.107 * & 0.118 & 0.047 * & 0.073 * & 0.112 \\
 & Layer Opt. Inv. MI & \textbf{0.042} & \textbf{0.065} & \textbf{0.065} & \textbf{0.056} & \textbf{0.088} & 0.077 & 0.036 * & 0.057 * & 0.064 \\
 & Layer Opt. Prog. MI & 0.078 * & 0.122 * & 0.164 & 0.082 * & 0.128 * & 0.174 & 0.081 * & 0.126 * & 0.226 \\
\bottomrule
\end{tabular}
}
\caption{Results on Mackey-Glass. Metrics marked with * indicate a statistically significant difference ($p<0.05$) compared to the best method (bold) in that metric.}
\label{tab:mackey_glass}
\end{table}

\begin{table}[ht]
\centering
\resizebox{10 cm}{!}{
\begin{tabular}{l l | l l l | l l l | l l l}
\toprule
\multirow{2}{*}{\textbf{Noise}} & \multirow{2}{*}{\textbf{Method}} & \multicolumn{3}{c|}{\textbf{Layers = 6}} & \multicolumn{3}{c|}{\textbf{Layers = 8}} & \multicolumn{3}{c}{\textbf{Layers = 10}} \\
& & \textbf{RMSE} & \textbf{NRMSE} & \textbf{CI Error} & \textbf{RMSE} & \textbf{NRMSE} & \textbf{CI Error} & \textbf{RMSE} & \textbf{NRMSE} & \textbf{CI Error} \\
\midrule
\multirow{16}{*}{0.1}
 & Standard & 0.132 * & 0.438 * & 0.212 & 0.138 * & 0.458 * & 0.253 & 0.143 * & 0.475 * & 0.285 \\
 & Unif. & 0.131 * & 0.434 * & 0.203 & 0.129 * & 0.428 * & 0.174 & 0.129 * & 0.428 * & 0.179 \\
 & Prog. & 0.128 * & 0.425 * & 0.177 & 0.131 * & 0.433 * & 0.201 & 0.133 * & 0.439 * & 0.216 \\
 & Inv. & \textbf{0.127} & \textbf{0.421} & \textbf{0.163} & \textbf{0.127} & \textbf{0.419} & 0.152 & \textbf{0.126} & \textbf{0.418} & \textbf{0.152} \\
 & Global Fix. & 0.129 * & 0.428 * & 0.186 & 0.130 * & 0.430 * & 0.183 & 0.130 * & 0.431 * & 0.185 \\
 & Global Opt. & 0.131 * & 0.434 * & 0.203 & 0.130 * & 0.430 * & 0.178 & 0.130 * & 0.431 * & 0.184 \\
 & Layer Opt. Unif. & 0.128 * & 0.425 * & 0.177 & 0.129 * & 0.428 * & 0.174 & 0.130 * & 0.428 * & 0.179 \\
 & Layer Opt. Inv. & 0.128 * & 0.425 * & 0.177 & \textbf{0.127} & \textbf{0.419} & \textbf{0.150} & \textbf{0.126} & \textbf{0.418} & \textbf{0.152} \\
 & Layer Opt. Prog. & 0.128 * & 0.423 * & 0.178 & 0.131 * & 0.433 * & 0.201 & 0.132 * & 0.437 * & 0.207 \\
 & Layer Fix. & 0.129 * & 0.427 * & 0.183 & 0.130 * & 0.428 * & 0.178 & 0.130 * & 0.429 * & 0.183 \\
 & Global Fix. MI & 0.130 * & 0.431 * & 0.195 & 0.131 * & 0.434 * & 0.191 & 0.132 * & 0.436 * & 0.198 \\
 & Global Opt. MI & 0.131 * & 0.434 * & 0.203 & 0.131 * & 0.433 * & 0.185 & 0.131 * & 0.435 * & 0.193 \\
 & Layer Fix. MI & 0.129 * & 0.428 * & 0.188 & 0.130 * & 0.429 * & 0.180 & 0.130 * & 0.430 * & 0.185 \\
 & Layer Opt. Unif. MI & 0.129 * & 0.425 * & 0.178 & 0.129 * & 0.428 * & 0.176 & 0.130 * & 0.429 * & 0.181 \\
 & Layer Opt. Inv. MI & \textbf{0.127} & \textbf{0.421} & 0.164 & \textbf{0.127} & \textbf{0.419} & 0.151 & \textbf{0.126} & \textbf{0.418} & 0.153 \\
 & Layer Opt. Prog. MI & 0.128 * & 0.424 * & 0.179 & 0.131 * & 0.433 * & 0.202 & 0.132 * & 0.437 * & 0.208 \\
\midrule
\multirow{16}{*}{0.25}
 & Standard & 0.151 * & 0.499 * & 0.307 & 0.163 * & 0.539 * & 0.376 & 0.179 * & 0.591 * & 0.461 \\
 & Unif. & 0.133 * & 0.438 * & 0.188 & 0.132 * & 0.436 * & 0.177 & 0.134 * & 0.443 * & 0.198 \\
 & Prog. & 0.137 * & 0.454 * & 0.214 & 0.142 * & 0.470 * & 0.262 & 0.151 * & 0.501 * & 0.323 \\
 & Inv. & \textbf{0.128} & \textbf{0.424} & \textbf{0.152} & \textbf{0.128} & \textbf{0.422} & 0.153 & \textbf{0.129} & \textbf{0.427} & \textbf{0.172} \\
 & Global Fix. & 0.133 * & 0.439 * & 0.183 & 0.133 * & 0.440 * & 0.189 & 0.136 * & 0.450 * & 0.217 \\
 & Global Opt. & 0.133 * & 0.441 * & 0.192 & 0.133 * & 0.439 * & 0.182 & 0.135 * & 0.447 * & 0.205 \\
 & Layer Opt. Unif. & 0.133 * & 0.438 * & 0.188 & 0.132 * & 0.436 * & 0.177 & 0.134 * & 0.443 * & 0.199 \\
 & Layer Opt. Inv. & \textbf{0.128} & \textbf{0.424} & \textbf{0.152} & \textbf{0.128} & \textbf{0.422} & \textbf{0.152} & \textbf{0.129} & \textbf{0.427} & \textbf{0.172} \\
 & Layer Opt. Prog. & 0.136 * & 0.451 * & 0.217 & 0.138 * & 0.457 * & 0.232 & 0.144 * & 0.476 * & 0.276 \\
 & Layer Fix. & 0.132 * & 0.438 * & 0.182 & 0.132 * & 0.438 * & 0.184 & 0.135 * & 0.446 * & 0.208 \\
 & Global Fix. MI & 0.135 * & 0.445 * & 0.201 & 0.136 * & 0.451 * & 0.218 & 0.142 * & 0.470 * & 0.263 \\
 & Global Opt. MI & 0.135 * & 0.445 * & 0.201 & 0.134 * & 0.443 * & 0.192 & 0.137 * & 0.454 * & 0.218 \\
 & Layer Fix. MI & 0.133 * & 0.439 * & 0.185 & 0.133 * & 0.440 * & 0.191 & 0.136 * & 0.449 * & 0.218 \\
 & Layer Opt. Unif. MI & 0.133 * & 0.439 * & 0.190 & 0.132 * & 0.436 * & 0.179 & 0.134 * & 0.444 * & 0.201 \\
 & Layer Opt. Inv. MI & \textbf{0.128} & \textbf{0.424} & \textbf{0.152} & \textbf{0.128} & \textbf{0.422} & 0.153 & \textbf{0.129} & 0.428 & 0.173 \\
 & Layer Opt. Prog. MI & 0.137 * & 0.452 * & 0.219 & 0.138 * & 0.458 * & 0.235 & 0.144 * & 0.477 * & 0.279 \\
\midrule
\multirow{16}{*}{0.4}
 & Standard & 0.179 * & 0.593 * & 0.431 & 0.201 * & 0.663 * & 0.541 & 0.229 * & 0.757 * & 0.672 \\
 & Unif. & 0.136 * & 0.450 * & 0.193 & 0.134 * & 0.444 * & 0.179 & 0.137 * & 0.453 * & 0.201 \\
 & Prog. & 0.146 * & 0.484 * & 0.261 & 0.148 * & 0.489 * & 0.277 & 0.156 * & 0.517 * & 0.328 \\
 & Inv. & \textbf{0.131} & 0.434 & \textbf{0.163} & \textbf{0.130} & \textbf{0.431} & \textbf{0.164} & \textbf{0.133} & \textbf{0.441} & \textbf{0.195} \\
 & Global Fix. & 0.138 * & 0.456 * & 0.207 & 0.139 * & 0.460 * & 0.223 & 0.145 * & 0.480 * & 0.270 \\
 & Global Opt. & 0.136 * & 0.450 * & 0.178 & 0.135 * & 0.448 * & 0.185 & 0.138 * & 0.458 * & 0.209 \\
 & Layer Opt. Unif. & 0.136 * & 0.450 * & 0.193 & 0.134 * & 0.444 * & 0.178 & 0.137 * & 0.453 * & 0.201 \\
 & Layer Opt. Inv. & \textbf{0.131} & \textbf{0.433} & \textbf{0.163} & \textbf{0.130} & \textbf{0.431} & \textbf{0.164} & \textbf{0.133} & \textbf{0.441} & \textbf{0.195} \\
 & Layer Opt. Prog. & 0.147 * & 0.485 * & 0.264 & 0.148 * & 0.489 * & 0.280 & 0.159 * & 0.524 * & 0.351 \\
 & Layer Fix. & 0.137 * & 0.452 * & 0.198 & 0.137 * & 0.454 * & 0.209 & 0.142 * & 0.469 * & 0.246 \\
 & Global Fix. MI & 0.143 * & 0.473 * & 0.243 & 0.147 * & 0.485 * & 0.276 & 0.158 * & 0.524 * & 0.350 \\
 & Global Opt. MI & 0.138 * & 0.455 * & 0.186 & 0.137 * & 0.453 * & 0.195 & 0.141 * & 0.467 * & 0.223 \\
 & Layer Fix. MI & 0.139 * & 0.459 * & 0.216 & 0.140 * & 0.462 * & 0.230 & 0.145 * & 0.481 * & 0.274 \\
 & Layer Opt. Unif. MI & 0.136 * & 0.451 * & 0.195 & 0.134 * & 0.445 * & 0.179 & 0.137 * & 0.454 * & 0.203 \\
 & Layer Opt. Inv. MI & \textbf{0.131} & 0.434 & \textbf{0.163} & \textbf{0.130} & 0.432 & 0.165 & \textbf{0.133} & 0.442 * & 0.197 \\
 & Layer Opt. Prog. MI & 0.147 * & 0.487 * & 0.269 & 0.148 * & 0.491 * & 0.284 & 0.159 * & 0.527 * & 0.356 \\
\midrule
\multirow{16}{*}{0.55}
 & Standard & 0.214 * & 0.707 * & 0.566 & 0.245 * & 0.811 * & 0.719 & 0.287 * & 0.948 * & 0.896 \\
 & Unif. & 0.139 * & 0.459 * & 0.189 & 0.138 * & 0.455 * & 0.196 & 0.141 * & 0.468 * & 0.228 \\
 & Prog. & 0.158 * & 0.524 * & 0.318 & 0.160 * & 0.529 * & 0.341 & 0.173 * & 0.571 * & 0.412 \\
 & Inv. & \textbf{0.135} & \textbf{0.446} & 0.177 & \textbf{0.134} & 0.445 & 0.181 & \textbf{0.139} & \textbf{0.459} & \textbf{0.223} \\
 & Global Fix. & 0.145 * & 0.480 * & 0.239 & 0.147 * & 0.488 * & 0.268 & 0.157 * & 0.520 * & 0.334 \\
 & Global Opt. & 0.140 * & 0.462 * & 0.194 & 0.139 * & 0.459 * & 0.204 & 0.143 * & 0.474 * & 0.239 \\
 & Layer Opt. Unif. & 0.139 * & 0.459 * & 0.187 & 0.138 * & 0.455 * & 0.196 & 0.142 * & 0.468 * & 0.229 \\
 & Layer Opt. Inv. & \textbf{0.135} & \textbf{0.446} & \textbf{0.176} & \textbf{0.134} & \textbf{0.444} & \textbf{0.180} & \textbf{0.139} & \textbf{0.459} & \textbf{0.223} \\
 & Layer Opt. Prog. & 0.159 * & 0.525 * & 0.318 & 0.160 * & 0.529 * & 0.340 & 0.175 * & 0.579 * & 0.428 \\
 & Layer Fix. & 0.143 * & 0.473 * & 0.227 & 0.144 * & 0.477 * & 0.246 & 0.151 * & 0.501 * & 0.298 \\
 & Global Fix. MI & 0.154 * & 0.510 * & 0.293 & 0.161 * & 0.532 * & 0.345 & 0.179 * & 0.592 * & 0.449 \\
 & Global Opt. MI & 0.142 * & 0.468 * & 0.204 & 0.141 * & 0.466 * & 0.218 & 0.147 * & 0.486 * & 0.258 \\
 & Layer Fix. MI & 0.147 * & 0.487 * & 0.253 & 0.149 * & 0.493 * & 0.278 & 0.158 * & 0.524 * & 0.340 \\
 & Layer Opt. Unif. MI & 0.139 * & 0.460 * & 0.188 & 0.138 * & 0.456 * & 0.197 & 0.142 * & 0.469 * & 0.231 \\
 & Layer Opt. Inv. MI & \textbf{0.135} & \textbf{0.446} & 0.178 & \textbf{0.134} & 0.445 & 0.181 & \textbf{0.139} & 0.460 * & 0.226 \\
 & Layer Opt. Prog. MI & 0.160 * & 0.528 * & 0.324 & 0.161 * & 0.531 * & 0.345 & 0.176 * & 0.583 * & 0.434 \\
\midrule
\multirow{16}{*}{0.7}
 & Standard & 0.252 * & 0.833 * & 0.706 & 0.294 * & 0.972 * & 0.902 & 0.348 * & 1.151 * & 1.125 \\
 & Unif. & 0.143 * & 0.473 * & 0.206 & 0.142 * & 0.470 * & 0.218 & \textbf{0.141} & \textbf{0.467} & 0.186 \\
 & Prog. & 0.173 * & 0.573 * & 0.382 & 0.174 * & 0.577 * & 0.411 & 0.192 * & 0.635 * & 0.503 \\
 & Inv. & \textbf{0.140} & 0.462 & 0.193 & \textbf{0.139} & \textbf{0.461} & 0.201 & 0.146 * & 0.482 * & 0.255 \\
 & Global Fix. & 0.154 * & 0.509 * & 0.277 & 0.158 * & 0.522 * & 0.318 & 0.172 * & 0.568 * & 0.404 \\
 & Global Opt. & 0.144 * & 0.477 * & 0.212 & 0.143 * & 0.475 * & 0.228 & 0.143 * & 0.474 * & 0.193 \\
 & Layer Opt. Unif. & 0.143 * & 0.473 * & 0.204 & 0.142 * & 0.469 * & 0.217 & 0.142 * & 0.469 * & 0.185 \\
 & Layer Opt. Inv. & \textbf{0.140} & \textbf{0.461} & \textbf{0.192} & \textbf{0.139} & \textbf{0.461} & \textbf{0.200} & 0.145 * & 0.481 * & 0.255 \\
 & Layer Opt. Prog. & 0.172 * & 0.569 * & 0.376 & 0.174 * & 0.574 * & 0.406 & 0.192 * & 0.637 * & 0.505 \\
 & Layer Fix. & 0.151 * & 0.499 * & 0.260 & 0.153 * & 0.506 * & 0.289 & 0.163 * & 0.539 * & 0.356 \\
 & Global Fix. MI & 0.168 * & 0.555 * & 0.351 & 0.177 * & 0.587 * & 0.421 & 0.203 * & 0.671 * & 0.554 \\
 & Global Opt. MI & 0.146 * & 0.484 * & 0.225 & 0.146 * & 0.483 * & 0.245 & 0.144 * & 0.477 * & \textbf{0.164} \\
 & Layer Fix. MI & 0.158 * & 0.521 * & 0.296 & 0.160 * & 0.531 * & 0.331 & 0.174 * & 0.574 * & 0.412 \\
 & Layer Opt. Unif. MI & 0.143 * & 0.474 * & 0.205 & 0.142 * & 0.470 * & 0.219 & 0.142 * & 0.470 * & 0.186 \\
 & Layer Opt. Inv. MI & \textbf{0.140} & 0.462 & 0.194 & 0.140 * & \textbf{0.461} & 0.201 & 0.146 * & 0.483 * & 0.258 \\
 & Layer Opt. Prog. MI & 0.173 * & 0.572 * & 0.381 & 0.174 * & 0.577 * & 0.411 & 0.194 * & 0.641 * & 0.512 \\
\bottomrule
\end{tabular}
}
\caption{Results on Narma10. Metrics marked with * indicate a statistically significant difference ($p<0.05$) compared to the best method (bold) in that metric.}
\label{tab:narma10}
\end{table}

\begin{table}[ht]
\centering
\resizebox{10 cm}{!}{
\begin{tabular}{l l | l l l | l l l | l l l}
\toprule
\multirow{2}{*}{\textbf{Noise}} & \multirow{2}{*}{\textbf{Method}} & \multicolumn{3}{c|}{\textbf{Layers = 6}} & \multicolumn{3}{c|}{\textbf{Layers = 8}} & \multicolumn{3}{c}{\textbf{Layers = 10}} \\
& & \textbf{RMSE} & \textbf{NRMSE} & \textbf{CI Error} & \textbf{RMSE} & \textbf{NRMSE} & \textbf{CI Error} & \textbf{RMSE} & \textbf{NRMSE} & \textbf{CI Error} \\
\midrule
\multirow{16}{*}{0.1}
 & Standard & 0.028 * & 0.056 * & 0.067 & 0.034 * & 0.068 * & 0.092 & 0.039 * & 0.079 * & 0.115 \\
 & Unif. & 0.027 * & 0.056 * & 0.064 & 0.032 * & 0.065 * & 0.086 & 0.034 * & 0.068 * & 0.086 \\
 & Prog. & 0.030 * & 0.061 * & 0.064 & \textbf{0.028} & \textbf{0.057} & 0.068 & 0.034 * & 0.068 * & 0.086 \\
 & Inv. & 0.031 * & 0.062 * & 0.072 & 0.032 * & 0.064 * & 0.075 & 0.032 & 0.064 & 0.072 \\
 & Global Fix. & 0.029 * & 0.060 * & 0.065 & 0.032 * & 0.065 * & 0.081 & 0.036 * & 0.074 * & 0.090 \\
 & Global Opt. & 0.027 * & 0.056 * & 0.064 & 0.032 * & 0.065 * & 0.086 & 0.035 * & 0.072 * & 0.092 \\
 & Layer Opt. Unif. & 0.028 * & 0.056 * & 0.067 & 0.032 * & 0.064 * & 0.076 & 0.034 * & 0.068 * & 0.086 \\
 & Layer Opt. Inv. & 0.030 * & 0.061 * & 0.064 & 0.032 * & 0.064 * & 0.076 & 0.032 & 0.064 & 0.072 \\
 & Layer Opt. Prog. & \textbf{0.026} & \textbf{0.053} & \textbf{0.055} & \textbf{0.028} & \textbf{0.057} & 0.068 & \textbf{0.030} & \textbf{0.062} & 0.080 \\
 & Layer Fix. & 0.029 * & 0.059 * & 0.064 & 0.031 * & 0.064 * & 0.078 & 0.035 * & 0.072 * & 0.086 \\
 & Global Fix. MI & 0.029 * & 0.059 * & 0.067 & 0.033 * & 0.067 * & 0.087 & 0.037 * & 0.076 * & 0.102 \\
 & Global Opt. MI & 0.027 * & 0.056 * & 0.064 & 0.032 * & 0.065 * & 0.086 & 0.038 * & 0.076 * & 0.101 \\
 & Layer Fix. MI & 0.029 * & 0.058 * & 0.065 & 0.032 * & 0.064 * & 0.081 & 0.035 * & 0.071 * & 0.089 \\
 & Layer Opt. Unif. MI & 0.028 * & 0.056 * & 0.067 & 0.032 * & 0.064 * & 0.077 & 0.034 * & 0.068 * & 0.087 \\
 & Layer Opt. Inv. MI & 0.030 * & 0.061 * & 0.065 & 0.031 * & 0.062 * & \textbf{0.067} & 0.031 & 0.063 & \textbf{0.066} \\
 & Layer Opt. Prog. MI & \textbf{0.026} & \textbf{0.053} & 0.056 & \textbf{0.028} & \textbf{0.057} & 0.069 & 0.031 * & \textbf{0.062} & 0.081 \\
\midrule
\multirow{16}{*}{0.25}
 & Standard & 0.048 * & 0.098 * & 0.129 & 0.066 * & 0.134 * & 0.188 & 0.088 * & 0.178 * & 0.270 \\
 & Unif. & 0.040 * & 0.080 * & 0.093 & 0.045 * & 0.091 * & 0.100 & 0.054 * & 0.110 * & 0.131 \\
 & Prog. & 0.040 * & 0.080 * & 0.093 & 0.046 * & 0.094 * & 0.119 & 0.061 * & 0.124 * & 0.174 \\
 & Inv. & 0.040 * & 0.080 * & 0.093 & 0.039 * & \textbf{0.078} & \textbf{0.079} & \textbf{0.039} & 0.080 * & \textbf{0.073} \\
 & Global Fix. & 0.041 * & 0.084 * & 0.102 & 0.046 * & 0.094 * & 0.111 & 0.058 * & 0.117 * & 0.140 \\
 & Global Opt. & 0.041 * & 0.082 * & 0.097 & 0.047 * & 0.095 * & 0.109 & 0.058 * & 0.117 * & 0.144 \\
 & Layer Opt. Unif. & 0.039 * & 0.080 * & 0.093 & 0.045 * & 0.090 * & 0.101 & 0.054 * & 0.110 * & 0.132 \\
 & Layer Opt. Inv. & 0.039 * & 0.080 * & 0.093 & \textbf{0.038} & \textbf{0.078} & \textbf{0.079} & \textbf{0.039} & 0.080 * & \textbf{0.073} \\
 & Layer Opt. Prog. & 0.038 & 0.076 & 0.089 & 0.046 * & 0.094 * & 0.118 & 0.061 * & 0.124 * & 0.171 \\
 & Layer Fix. & 0.041 * & 0.082 * & 0.099 & 0.045 * & 0.091 * & 0.111 & 0.055 * & 0.113 * & 0.129 \\
 & Global Fix. MI & 0.042 * & 0.086 * & 0.104 & 0.049 * & 0.100 * & 0.126 & 0.064 * & 0.129 * & 0.169 \\
 & Global Opt. MI & 0.042 * & 0.086 * & 0.104 & 0.050 * & 0.102 * & 0.124 & 0.064 * & 0.129 * & 0.166 \\
 & Layer Fix. MI & 0.040 * & 0.082 * & 0.096 & 0.045 * & 0.092 * & 0.110 & 0.056 * & 0.114 * & 0.135 \\
 & Layer Opt. Unif. MI & 0.040 * & 0.081 * & 0.095 & 0.044 * & 0.090 * & 0.103 & 0.054 * & 0.111 * & 0.135 \\
 & Layer Opt. Inv. MI & \textbf{0.037} & \textbf{0.075} & \textbf{0.080} & \textbf{0.038} & \textbf{0.078} & 0.081 & \textbf{0.039} & \textbf{0.079} & 0.074 \\
 & Layer Opt. Prog. MI & 0.038 & 0.077 & 0.091 & 0.047 * & 0.095 * & 0.121 & 0.062 * & 0.126 * & 0.175 \\
\midrule
\multirow{16}{*}{0.4}
 & Standard & 0.073 * & 0.149 * & 0.197 & 0.103 * & 0.209 * & 0.295 & 0.138 * & 0.279 * & 0.428 \\
 & Unif. & 0.050 * & 0.101 * & 0.109 & 0.056 * & 0.114 * & 0.132 & 0.068 * & 0.138 * & 0.157 \\
 & Prog. & 0.062 * & 0.126 * & 0.153 & 0.069 * & 0.140 * & 0.181 & 0.090 * & 0.183 * & 0.246 \\
 & Inv. & 0.039 * & 0.079 * & \textbf{0.065} & 0.046 * & 0.094 * & 0.089 & 0.048 * & 0.097 * & 0.096 \\
 & Global Fix. & 0.052 * & 0.106 * & 0.125 & 0.058 * & 0.118 * & 0.138 & 0.073 * & 0.149 * & 0.184 \\
 & Global Opt. & 0.051 * & 0.104 * & 0.116 & 0.059 * & 0.120 * & 0.143 & 0.073 * & 0.148 * & 0.174 \\
 & Layer Opt. Unif. & 0.049 * & 0.100 * & 0.110 & 0.056 * & 0.114 * & 0.132 & 0.068 * & 0.138 * & 0.158 \\
 & Layer Opt. Inv. & \textbf{0.038} & 0.078 * & \textbf{0.065} & \textbf{0.044} & 0.090 * & \textbf{0.075} & \textbf{0.047} & \textbf{0.096} & \textbf{0.095} \\
 & Layer Opt. Prog. & 0.053 * & 0.108 * & 0.128 & 0.067 * & 0.135 * & 0.176 & 0.088 * & 0.179 * & 0.247 \\
 & Layer Fix. & 0.051 * & 0.104 * & 0.120 & 0.057 * & 0.115 * & 0.134 & 0.070 * & 0.141 * & 0.166 \\
 & Global Fix. MI & 0.054 * & 0.110 * & 0.133 & 0.064 * & 0.130 * & 0.166 & 0.087 * & 0.177 * & 0.246 \\
 & Global Opt. MI & 0.054 * & 0.109 * & 0.128 & 0.064 * & 0.130 * & 0.165 & 0.081 * & 0.164 * & 0.205 \\
 & Layer Fix. MI & 0.051 * & 0.103 * & 0.119 & 0.057 * & 0.116 * & 0.136 & 0.073 * & 0.148 * & 0.189 \\
 & Layer Opt. Unif. MI & 0.049 * & 0.100 * & 0.112 & 0.057 * & 0.115 * & 0.137 & 0.068 * & 0.138 * & 0.162 \\
 & Layer Opt. Inv. MI & \textbf{0.038} & \textbf{0.076} & 0.066 & \textbf{0.044} & \textbf{0.089} & 0.076 & \textbf{0.047} & \textbf{0.096} & 0.097 \\
 & Layer Opt. Prog. MI & 0.054 * & 0.109 * & 0.131 & 0.068 * & 0.138 * & 0.180 & 0.089 * & 0.181 * & 0.253 \\
\midrule
\multirow{16}{*}{0.55}
 & Standard & 0.099 * & 0.201 * & 0.267 & 0.141 * & 0.286 * & 0.405 & 0.188 * & 0.381 * & 0.587 \\
 & Unif. & 0.059 * & 0.120 * & 0.134 & 0.065 * & 0.133 * & 0.140 & 0.079 * & 0.161 * & 0.168 \\
 & Prog. & 0.073 * & 0.148 * & 0.184 & 0.086 * & 0.174 * & 0.230 & 0.113 * & 0.230 * & 0.321 \\
 & Inv. & 0.043 * & 0.087 * & \textbf{0.075} & 0.052 * & 0.106 * & 0.083 & \textbf{0.057} & 0.116 * & 0.122 \\
 & Global Fix. & 0.060 * & 0.122 * & 0.135 & 0.069 * & 0.140 * & 0.162 & 0.091 * & 0.184 * & 0.238 \\
 & Global Opt. & 0.061 * & 0.124 * & 0.142 & 0.069 * & 0.139 * & 0.155 & 0.086 * & 0.174 * & 0.188 \\
 & Layer Opt. Unif. & 0.058 * & 0.117 * & 0.124 & 0.065 * & 0.132 * & 0.142 & 0.080 * & 0.162 * & 0.169 \\
 & Layer Opt. Inv. & \textbf{0.042} & 0.086 * & \textbf{0.075} & 0.052 * & 0.105 * & \textbf{0.082} & \textbf{0.057} & \textbf{0.115} & \textbf{0.121} \\
 & Layer Opt. Prog. & 0.069 * & 0.140 * & 0.169 & 0.085 * & 0.172 * & 0.227 & 0.113 * & 0.230 * & 0.324 \\
 & Layer Fix. & 0.059 * & 0.119 * & 0.132 & 0.067 * & 0.136 * & 0.154 & 0.084 * & 0.171 * & 0.212 \\
 & Global Fix. MI & 0.064 * & 0.131 * & 0.156 & 0.080 * & 0.163 * & 0.212 & 0.113 * & 0.230 * & 0.328 \\
 & Global Opt. MI & 0.065 * & 0.132 * & 0.157 & 0.074 * & 0.151 * & 0.182 & 0.095 * & 0.194 * & 0.221 \\
 & Layer Fix. MI & 0.059 * & 0.121 * & 0.138 & 0.070 * & 0.142 * & 0.169 & 0.092 * & 0.186 * & 0.247 \\
 & Layer Opt. Unif. MI & 0.057 * & 0.116 * & 0.127 & 0.065 * & 0.133 * & 0.146 & 0.080 * & 0.162 * & 0.172 \\
 & Layer Opt. Inv. MI & \textbf{0.042} & \textbf{0.085} & 0.077 & \textbf{0.051} & \textbf{0.104} & 0.083 & \textbf{0.057} & \textbf{0.115} & 0.123 \\
 & Layer Opt. Prog. MI & 0.070 * & 0.142 * & 0.173 & 0.086 * & 0.175 * & 0.233 & 0.115 * & 0.234 * & 0.332 \\
\midrule
\multirow{16}{*}{0.7}
 & Standard & 0.125 * & 0.253 * & 0.338 & 0.179 * & 0.363 * & 0.515 & 0.238 * & 0.484 * & 0.746 \\
 & Unif. & 0.065 * & 0.133 * & 0.141 & 0.076 * & 0.154 * & 0.165 & 0.088 * & 0.180 * & 0.198 \\
 & Prog. & 0.086 * & 0.174 * & 0.217 & 0.102 * & 0.207 * & 0.277 & 0.137 * & 0.279 * & 0.400 \\
 & Inv. & 0.048 * & 0.097 * & \textbf{0.087} & 0.061 * & 0.124 * & 0.096 & \textbf{0.067} & 0.136 * & 0.149 \\
 & Global Fix. & 0.068 * & 0.138 * & 0.155 & 0.081 * & 0.165 * & 0.193 & 0.109 * & 0.221 * & 0.295 \\
 & Global Opt. & 0.067 * & 0.137 * & 0.151 & 0.079 * & 0.161 * & 0.182 & 0.095 * & 0.193 * & 0.220 \\
 & Layer Opt. Unif. & 0.065 * & 0.131 * & 0.142 & 0.075 * & 0.153 * & 0.166 & 0.089 * & 0.180 * & 0.198 \\
 & Layer Opt. Inv. & \textbf{0.047} & \textbf{0.096} & \textbf{0.087} & 0.061 & \textbf{0.123} & \textbf{0.095} & \textbf{0.067} & \textbf{0.135} & \textbf{0.148} \\
 & Layer Opt. Prog. & 0.083 * & 0.169 * & 0.208 & 0.102 * & 0.208 * & 0.278 & 0.138 * & 0.280 * & 0.402 \\
 & Layer Fix. & 0.066 * & 0.135 * & 0.148 & 0.078 * & 0.158 * & 0.176 & 0.100 * & 0.203 * & 0.261 \\
 & Global Fix. MI & 0.076 * & 0.155 * & 0.186 & 0.098 * & 0.199 * & 0.260 & 0.140 * & 0.284 * & 0.412 \\
 & Global Opt. MI & 0.072 * & 0.145 * & 0.170 & 0.086 * & 0.175 * & 0.215 & 0.106 * & 0.216 * & 0.259 \\
 & Layer Fix. MI & 0.069 * & 0.141 * & 0.163 & 0.084 * & 0.170 * & 0.205 & 0.112 * & 0.227 * & 0.308 \\
 & Layer Opt. Unif. MI & 0.065 * & 0.131 * & 0.146 & 0.076 * & 0.154 * & 0.173 & 0.089 * & 0.181 * & 0.202 \\
 & Layer Opt. Inv. MI & \textbf{0.047} & \textbf{0.096} & 0.089 & \textbf{0.060} & \textbf{0.123} & 0.097 & \textbf{0.067} & 0.136 & 0.151 \\
 & Layer Opt. Prog. MI & 0.085 * & 0.172 * & 0.212 & 0.104 * & 0.212 * & 0.286 & 0.141 * & 0.286 * & 0.410 \\
\bottomrule
\end{tabular}
}
\caption{Results on MSO. Metrics marked with * indicate a statistically significant difference ($p<0.05$) compared to the best method (bold) in that metric.}
\label{tab:mso}
\end{table}
\begin{table}[htpb]
\centering
 \resizebox{14 cm}{!}{ \begin{tabular}{lcccccccccc|c}
\toprule
Method & C1 & C2 & F1 & F2 & M1 & M2 & M3 & P & S1 & S2 & Mean $\downarrow$ \\
\midrule
Persistence & 21.67 & 29.77 & 65.06 & 61.81 & 45.76 & 53.29 & 52.48 & 50.86 & 44.82 & 26.51 & 45.20 \\
Leaky ESN & 13.11 & 10.68 & 47.73 & 25.10 & 16.86 & 19.84 & 28.04 & 14.13 & 33.14 & 8.08 & 21.67 \\
R-ESN & 13.04 & 10.72 & 47.10 & 25.04 & 17.07 & 19.51 & 27.97 & 14.77 & 32.82 & 8.08 & 21.61 \\
Deep ESN Inv. & 13.25 & 11.01 & 37.64 & 24.84 & 17.43 & 18.88 & 27.29 & 23.96 & 30.49 & 8.38 & 21.32 \\
EuSN & 13.25 & 10.15 & 49.55 & 25.71 & 16.80 & 19.86 & 28.19 & 4.29 & 35.18 & 7.76 & 21.07 \\
Deep ESN PCA & 13.17 & 10.86 & 37.29 & 24.81 & 17.58 & 18.74 & 27.24 & 18.37 & 30.12 & 8.29 & 20.65 \\
Deep ESN Prog. & 13.19 & 10.88 & 37.56 & 24.63 & 17.44 & 18.72 & 27.41 & 16.92 & 30.12 & 8.31 & 20.52 \\
Deep ESN Unif. & 13.13 & 10.83 & 37.01 & 24.59 & 17.51 & 18.64 & 27.07 & 15.30 & 29.87 & 8.29 & 20.22 \\
Deep ESN & 13.13 & 10.82 & 37.00 & 24.59 & 17.53 & 18.64 & 27.06 & 15.26 & 29.86 & 8.29 & 20.22 \\
MRPedESN & 13.11 & 11.19 & 38.35 & 24.48 & 17.59 & 18.96 & 27.18 & 8.66 & 30.76 & 8.65 & 19.89 \\
DRPedESN & 12.22 & 10.76 & 35.46 & 24.01 & 17.59 & 18.49 & 26.47 & 7.38 & 28.63 & 8.30 & 18.93 \\
Deep ESN Layer Opt. Inv. & 12.65 & 10.46 & 35.75 & 24.41 & 16.66 & 18.46 & 26.45 & 6.83 & 28.65 & 8.07 & 18.84 \\
Deep ESN Layer Opt. Unif. & 12.65 & 10.41 & 35.75 & 24.33 & 17.11 & 18.37 & 26.45 & 5.68 & 28.65 & 8.04 & 18.75 \\
Deep ESN Layer Opt. Inv. MI & 12.56 & 10.44 & 35.34 & 24.28 & 16.73 & 18.51 & 26.31 & 5.47 & 28.40 & 8.06 & 18.61 \\
Deep ESN Layer Fix. & 12.57 & 10.38 & 35.28 & 24.47 & 17.07 & 18.31 & 26.19 & 5.38 & 28.38 & 8.04 & 18.61 \\
Deep ESN Layer Opt. Unif. MI & 12.56 & 10.39 & 35.34 & 24.28 & 17.53 & 18.36 & 26.31 & 4.84 & 28.40 & 8.04 & 18.61 \\
Deep ESN Global Fix. & 12.56 & 10.38 & 35.20 & 24.44 & 17.04 & 18.30 & 26.16 & 5.30 & 28.33 & 8.04 & 18.57 \\
Deep ESN Global Opt. & 12.19 & 10.43 & 33.50 & 24.34 & 17.51 & 18.38 & 26.46 & 5.65 & 28.72 & 8.05 & 18.52 \\
Deep ESN Layer Fix. MI & 12.43 & 10.45 & 34.63 & 24.41 & 17.48 & 18.49 & 25.88 & 5.23 & 28.00 & 8.05 & 18.50 \\
Deep ESN Global Fix. MI & 12.41 & 10.45 & 34.60 & 24.43 & 17.49 & 18.47 & 25.82 & 5.18 & 28.00 & 8.07 & 18.49 \\
Deep ESN Global Opt. MI & 12.19 & 10.43 & 33.50 & 24.60 & 17.51 & 18.41 & 26.35 & 4.93 & 27.48 & 8.07 & 18.35 \\
Deep ESN Layer Opt. Prog. MI & 11.40 & 10.39 & 33.23 & 24.28 & 17.41 & 18.36 & 26.31 & 4.18 & 27.10 & 8.04 & 18.07 \\
Deep ESN Layer Opt. Prog. & 11.35 & 10.41 & 33.34 & 24.33 & 17.42 & 18.37 & 25.27 & 4.19 & 27.01 & 8.04 & 17.97 \\
Deep ESN IP & 11.58 & 9.76 & 23.90 & 23.62 & 15.45 & 19.31 & 25.87 & 11.30 & 24.47 & 7.83 & 17.31 \\
LSTM MCD & 10.22 & 9.64 & 26.57 & 23.72 & 15.22 & 17.32 & 26.91 & 9.21 & 19.97 & 7.07 & 16.58 \\
GRU & \textbf{9.76} & 10.20 & \textbf{19.10} & 19.00 & 16.14 & \textbf{14.59} & 22.50 & \textbf{3.97} & 20.76 & 7.20 & 14.32 \\
LSTM & 10.10 & \textbf{8.99} & 19.30 & \textbf{18.42} & \textbf{15.15} & 14.86 & \textbf{20.44} & 4.25 & \textbf{19.76} & \textbf{6.72} & \textbf{13.80} \\
\bottomrule
\end{tabular} }
\caption{Comparison of methods using the mean RMSE among evaluation days. The last column represents the mean across all datasets.}
\label{tab:nrmse}
\end{table}

\begin{table}[htpb]
\centering
 \resizebox{14 cm}{!}{ \begin{tabular}{lcccccccccc|c}
\toprule
Method & C1 & C2 & F1 & F2 & M1 & M2 & M3 & P & S1 & S2 & Mean $\downarrow$ \\
\midrule
Persistence & 6.40 & 9.52 & 0.30 & 15.07 & 14.11 & 10.53 & 8.25 & 7.31 & 2.40 & 5.31 & 7.92 \\
EuSN & 3.22 & 2.97 & 15.66 & 10.72 & 2.57 & 3.64 & 9.31 & 1.82 & 10.20 & 5.29 & 6.54 \\
R-ESN & 3.74 & 2.91 & 13.08 & 9.69 & 3.28 & 5.13 & 8.05 & 1.78 & 5.48 & 5.95 & 5.91 \\
Leaky ESN & 3.64 & 2.94 & 13.52 & 9.53 & 3.07 & 5.15 & 8.14 & 1.77 & 5.35 & 5.87 & 5.90 \\
MRPedESN & 5.00 & 3.22 & 7.93 & 6.72 & 1.83 & 3.25 & 5.17 & 1.75 & 4.32 & 6.26 & 4.54 \\
DRPedESN & 4.64 & 2.99 & 6.48 & 5.96 & 1.58 & 2.51 & 4.45 & 1.73 & 3.43 & 5.94 & 3.97 \\
Deep ESN Inv. & 4.71 & \textbf{2.75} & 4.00 & 5.14 & 2.72 & 3.79 & 4.03 & 1.80 & 4.09 & 6.31 & 3.93 \\
Deep ESN Prog. & 4.45 & 2.81 & 4.30 & 4.46 & 2.25 & 3.41 & 4.25 & 1.72 & 4.09 & 6.26 & 3.80 \\
Deep ESN PCA & 4.57 & 3.01 & 3.98 & 4.25 & 2.17 & 3.25 & 3.96 & 1.75 & 3.61 & 6.33 & 3.69 \\
Deep ESN Unif. & 4.49 & 2.88 & 3.85 & 4.23 & 2.15 & 3.13 & 3.76 & 1.72 & 3.70 & 6.23 & 3.61 \\
Deep ESN & 4.48 & 2.88 & 3.84 & 4.23 & 2.11 & 3.12 & 3.75 & 1.72 & 3.68 & 6.23 & 3.60 \\
Deep ESN Layer Opt. Inv. & 3.88 & 2.87 & 3.05 & 4.28 & 1.54 & 1.97 & 2.83 & 1.73 & 3.35 & 6.08 & 3.16 \\
Deep ESN Layer Opt. Unif. & 3.88 & 3.15 & 3.05 & 3.66 & 2.00 & 1.76 & 2.83 & 1.68 & 3.35 & 6.00 & 3.14 \\
Deep ESN Global Opt. & 4.53 & 3.15 & 2.22 & 3.65 & 2.15 & 1.79 & 2.80 & 1.68 & 3.22 & 6.02 & 3.12 \\
Deep ESN Layer Opt. Unif. MI & 3.84 & 3.23 & 2.77 & 3.51 & 2.11 & 1.20 & 2.65 & 1.70 & 3.43 & 5.96 & 3.04 \\
Deep ESN Layer Opt. Inv. MI & 3.84 & 2.93 & 2.77 & 3.99 & 1.32 & 1.56 & 2.65 & 1.71 & 3.43 & 6.04 & 3.03 \\
Deep ESN Layer Fix. & 3.91 & 3.20 & 2.83 & 3.98 & 1.75 & 1.48 & 2.58 & 1.69 & 2.80 & 5.96 & 3.02 \\
Deep ESN Global Opt. MI & 4.53 & 3.25 & 2.22 & 4.27 & 2.15 & 1.39 & 2.62 & 1.70 & 1.85 & 5.99 & 3.00 \\
Deep ESN Global Fix. & 3.91 & 3.21 & 2.77 & 3.91 & 1.73 & 1.40 & 2.55 & 1.69 & 2.71 & 5.96 & 2.98 \\
Deep ESN Layer Fix. MI & 3.94 & 3.22 & 2.54 & 3.82 & 2.27 & 1.70 & 2.29 & 1.69 & 2.48 & 5.88 & 2.98 \\
Deep ESN Layer Opt. Prog. & 4.79 & 3.15 & 2.81 & 3.66 & 2.24 & 1.76 & 2.37 & 0.23 & 2.69 & 6.00 & 2.97 \\
Deep ESN Global Fix. MI & 4.05 & 3.25 & 2.47 & 3.68 & 2.25 & 1.60 & 2.23 & 1.69 & 2.25 & 5.88 & 2.93 \\
Deep ESN Layer Opt. Prog. MI & 4.90 & 3.23 & 2.67 & 3.51 & 2.22 & 1.20 & 2.65 & 0.25 & 2.65 & 5.96 & 2.92 \\
LSTM & 3.48 & 3.52 & 3.23 & 2.97 & 0.62 & 0.21 & 0.80 & 1.74 & \textbf{1.29} & \textbf{4.62} & 2.25 \\
LSTM MCD & 4.18 & 3.41 & 0.85 & \textbf{1.91} & \textbf{0.38} & 0.89 & 1.78 & 1.83 & 1.36 & 4.99 & 2.16 \\
GRU & 3.62 & 3.13 & \textbf{0.28} & 2.16 & 0.60 & 1.03 & 3.55 & \textbf{0.18} & 1.98 & 4.67 & 2.12 \\
Deep ESN IP & \textbf{3.21} & 2.87 & 0.42 & 3.49 & 0.93 & \textbf{0.07} & \textbf{0.53} & 1.90 & 1.31 & 5.27 & \textbf{2.00} \\
\bottomrule
\end{tabular} }
\caption{Comparison of methods using the minimum RMSE among evaluation days. The last column represents the mean across all datasets.}
\label{tab:min_rmse}
\end{table}

\begin{table}[htpb]
\centering
 \resizebox{14 cm}{!}{ \begin{tabular}{lcccccccccc|c}
\toprule
Method & C1 & C2 & F1 & F2 & M1 & M2 & M3 & P & S1 & S2 & Mean $\downarrow$ \\
\midrule
Persistence & 4.70 & 8.86 & 42.33 & 38.20 & 20.94 & 28.40 & 27.54 & 25.87 & 20.09 & 7.03 & 22.40 \\
EuSN & 1.76 & 1.03 & 24.55 & 6.61 & 2.82 & 3.94 & 7.94 & 0.18 & 12.38 & 0.60 & 6.18 \\
Leaky ESN & 1.72 & 1.14 & 22.78 & 6.30 & 2.84 & 3.93 & 7.86 & 2.00 & 10.98 & 0.65 & 6.02 \\
R-ESN & 1.70 & 1.15 & 22.19 & 6.27 & 2.91 & 3.80 & 7.82 & 2.18 & 10.77 & 0.65 & 5.95 \\
Deep ESN Inv. & 1.76 & 1.21 & 14.17 & 6.17 & 3.04 & 3.56 & 7.44 & 5.74 & 9.30 & 0.70 & 5.31 \\
Deep ESN PCA & 1.73 & 1.18 & 13.91 & 6.15 & 3.09 & 3.51 & 7.42 & 3.38 & 9.07 & 0.69 & 5.01 \\
Deep ESN Prog. & 1.74 & 1.18 & 14.11 & 6.07 & 3.04 & 3.50 & 7.51 & 2.86 & 9.07 & 0.69 & 4.98 \\
MRPedESN & 1.72 & 1.25 & 14.71 & 5.99 & 3.09 & 3.59 & 7.39 & 0.75 & 9.46 & 0.75 & 4.87 \\
Deep ESN Unif. & 1.72 & 1.17 & 13.70 & 6.05 & 3.07 & 3.47 & 7.33 & 2.34 & 8.92 & 0.69 & 4.85 \\
Deep ESN & 1.72 & 1.17 & 13.69 & 6.04 & 3.07 & 3.47 & 7.32 & 2.33 & 8.92 & 0.69 & 4.84 \\
Deep ESN Layer Opt. Inv. & 1.60 & 1.09 & 12.78 & 5.96 & 2.78 & 3.41 & 7.00 & 0.47 & 8.21 & 0.65 & 4.39 \\
DRPedESN & 1.49 & 1.16 & 12.57 & 5.77 & 3.09 & 3.42 & 7.01 & 0.55 & 8.19 & 0.69 & 4.39 \\
Deep ESN Layer Opt. Unif. & 1.60 & 1.08 & 12.78 & 5.92 & 2.93 & 3.38 & 7.00 & 0.32 & 8.21 & 0.65 & 4.39 \\
Deep ESN Layer Opt. Unif. MI & 1.58 & 1.08 & 12.49 & 5.90 & 3.07 & 3.37 & 6.92 & 0.23 & 8.06 & 0.65 & 4.34 \\
Deep ESN Layer Opt. Inv. MI & 1.58 & 1.09 & 12.49 & 5.90 & 2.80 & 3.43 & 6.92 & 0.30 & 8.06 & 0.65 & 4.32 \\
Deep ESN Layer Fix. & 1.58 & 1.08 & 12.44 & 5.99 & 2.91 & 3.35 & 6.86 & 0.29 & 8.05 & 0.65 & 4.32 \\
Deep ESN Global Fix. & 1.58 & 1.08 & 12.39 & 5.97 & 2.90 & 3.35 & 6.84 & 0.28 & 8.03 & 0.65 & 4.31 \\
Deep ESN Layer Fix. MI & 1.54 & 1.09 & 11.99 & 5.96 & 3.05 & 3.42 & 6.70 & 0.27 & 7.84 & 0.65 & 4.25 \\
Deep ESN Global Fix. MI & 1.54 & 1.09 & 11.97 & 5.97 & 3.06 & 3.41 & 6.67 & 0.27 & 7.84 & 0.65 & 4.25 \\
Deep ESN Global Opt. & 1.49 & 1.09 & 11.22 & 5.92 & 3.07 & 3.38 & 7.00 & 0.32 & 8.25 & 0.65 & 4.24 \\
Deep ESN Global Opt. MI & 1.49 & 1.09 & 11.22 & 6.05 & 3.07 & 3.39 & 6.94 & 0.24 & 7.55 & 0.65 & 4.17 \\
Deep ESN Layer Opt. Prog. MI & 1.30 & 1.08 & 11.04 & 5.90 & 3.03 & 3.37 & 6.92 & 0.17 & 7.35 & 0.65 & 4.08 \\
Deep ESN Layer Opt. Prog. & 1.29 & 1.08 & 11.11 & 5.92 & 3.04 & 3.38 & 6.39 & 0.18 & 7.30 & 0.65 & 4.03 \\
Deep ESN IP & 1.34 & 0.95 & 5.71 & 5.58 & 2.39 & 3.73 & 6.69 & 1.28 & 5.99 & 0.61 & 3.43 \\
LSTM MCD & 1.04 & 0.93 & 7.06 & 5.62 & 2.32 & 3.00 & 7.24 & 0.85 & 3.99 & 0.50 & 3.26 \\
GRU & \textbf{0.95} & 1.04 & \textbf{3.65} & 3.61 & 2.61 & \textbf{2.13} & 5.06 & \textbf{0.16} & 4.31 & 0.52 & 2.40 \\
LSTM & 1.02 & \textbf{0.81} & 3.73 & \textbf{3.39} & \textbf{2.29} & 2.21 & \textbf{4.18} & 0.18 & \textbf{3.91} & \textbf{0.45} & \textbf{2.22} \\
\bottomrule
\end{tabular} }
\caption{Comparison of methods using the mean MSE among evaluation days. The last column represents the mean across all datasets.}
\label{tab:nmse}
\end{table}

\begin{table}[htpb]
\centering
 \resizebox{14 cm}{!}{ \begin{tabular}{lcccccccccc|c}
\toprule
Method & C1 & C2 & F1 & F2 & M1 & M2 & M3 & P & S1 & S2 & Mean $\downarrow$ \\
\midrule
Persistence & 0.410 & 0.906 & \textbf{$9.26 \cdot 10^{-4}$} & 2.271 & 1.991 & 1.108 & 0.681 & 0.534 & 0.058 & 0.282 & 0.824 \\
EuSN & \textbf{0.103} & 0.088 & 2.452 & 1.150 & 0.066 & 0.133 & 0.867 & 0.033 & 1.041 & 0.279 & 0.621 \\
Leaky ESN & 0.132 & 0.086 & 1.827 & 0.908 & 0.094 & 0.265 & 0.662 & 0.031 & 0.286 & 0.344 & 0.464 \\
R-ESN & 0.140 & 0.085 & 1.710 & 0.938 & 0.107 & 0.263 & 0.648 & 0.032 & 0.301 & 0.354 & 0.458 \\
MRPedESN & 0.250 & 0.104 & 0.629 & 0.452 & 0.033 & 0.106 & 0.267 & 0.031 & 0.186 & 0.391 & 0.245 \\
DRPedESN & 0.216 & 0.089 & 0.421 & 0.355 & 0.025 & 0.063 & 0.198 & 0.030 & 0.118 & 0.353 & 0.187 \\
Deep ESN Inv. & 0.222 & \textbf{0.075} & 0.160 & 0.264 & 0.074 & 0.144 & 0.162 & 0.032 & 0.167 & 0.398 & 0.170 \\
Deep ESN Prog. & 0.198 & 0.079 & 0.185 & 0.199 & 0.050 & 0.117 & 0.181 & 0.030 & 0.167 & 0.392 & 0.160 \\
Deep ESN PCA & 0.209 & 0.090 & 0.159 & 0.181 & 0.047 & 0.106 & 0.157 & 0.031 & 0.130 & 0.401 & 0.151 \\
Deep ESN Unif. & 0.201 & 0.083 & 0.148 & 0.179 & 0.046 & 0.098 & 0.141 & 0.029 & 0.137 & 0.388 & 0.145 \\
Deep ESN & 0.201 & 0.083 & 0.147 & 0.179 & 0.045 & 0.098 & 0.141 & 0.029 & 0.136 & 0.388 & 0.145 \\
Deep ESN Layer Opt. Inv. & 0.150 & 0.082 & 0.093 & 0.183 & 0.024 & 0.039 & 0.080 & 0.030 & 0.112 & 0.370 & 0.116 \\
Deep ESN Global Opt. & 0.206 & 0.100 & 0.049 & 0.133 & 0.046 & 0.032 & 0.079 & 0.028 & 0.103 & 0.362 & 0.114 \\
Deep ESN Layer Opt. Unif. & 0.150 & 0.099 & 0.093 & 0.134 & 0.040 & 0.031 & 0.080 & 0.028 & 0.112 & 0.360 & 0.113 \\
Deep ESN Layer Opt. Prog. & 0.230 & 0.099 & 0.079 & 0.134 & 0.050 & 0.031 & 0.056 & \textbf{$5.31 \cdot 10^{-4}$} & 0.072 & 0.360 & 0.111 \\
Deep ESN Global Opt. MI & 0.206 & 0.106 & 0.049 & 0.183 & 0.046 & 0.019 & 0.069 & 0.029 & 0.034 & 0.358 & 0.110 \\
Deep ESN Layer Opt. Prog. MI & 0.240 & 0.104 & 0.072 & 0.123 & 0.049 & 0.014 & 0.070 & \textbf{$6.13 \cdot 10^{-4}$} & 0.070 & 0.355 & 0.110 \\
Deep ESN Layer Opt. Inv. MI & 0.147 & 0.086 & 0.077 & 0.159 & 0.018 & 0.024 & 0.070 & 0.029 & 0.118 & 0.365 & 0.109 \\
Deep ESN Layer Opt. Unif. MI & 0.147 & 0.104 & 0.077 & 0.123 & 0.045 & 0.014 & 0.070 & 0.029 & 0.118 & 0.355 & 0.108 \\
Deep ESN Layer Fix. & 0.153 & 0.102 & 0.080 & 0.158 & 0.031 & 0.022 & 0.067 & 0.029 & 0.078 & 0.355 & 0.107 \\
Deep ESN Global Fix. & 0.153 & 0.103 & 0.077 & 0.153 & 0.030 & 0.020 & 0.065 & 0.028 & 0.074 & 0.355 & 0.106 \\
Deep ESN Layer Fix. MI & 0.155 & 0.104 & 0.065 & 0.146 & 0.051 & 0.029 & 0.053 & 0.029 & 0.061 & 0.345 & 0.104 \\
Deep ESN Global Fix. MI & 0.164 & 0.106 & 0.061 & 0.136 & 0.051 & 0.026 & 0.050 & 0.028 & 0.051 & 0.345 & 0.102 \\
LSTM & 0.121 & 0.124 & 0.104 & 0.088 & $3.87 \cdot 10^{-3}$ & $4.30 \cdot 10^{-4}$ & $6.42 \cdot 10^{-3}$ & 0.030 & \textbf{0.017} & \textbf{0.214} & 0.071 \\
LSTM MCD & 0.175 & 0.116 & $7.28 \cdot 10^{-3}$ & \textbf{0.036} & $\mathbf{1.42 \cdot 10^{-3}}$ & $7.86 \cdot 10^{-3}$ & 0.032 & 0.034 & 0.018 & 0.249 & 0.068 \\
GRU & 0.131 & 0.098 & $\mathbf{7.65 \cdot 10^{-4}}$ & 0.047 & $3.63 \cdot 10^{-3}$ & 0.011 & 0.126 & $\mathbf{3.34 \cdot 10^{-4}}$ & 0.039 & 0.218 & 0.067 \\
Deep ESN IP & \textbf{0.103} & 0.082 & $1.73 \cdot 10^{-3}$ & 0.122 & $8.61 \cdot 10^{-3}$ & $\mathbf{4.64 \cdot 10^{-5}}$ & $\mathbf{2.79 \cdot 10^{-3}}$ & 0.036 & \textbf{0.017} & 0.278 & \textbf{0.065} \\
\bottomrule
\end{tabular} }
\caption{Comparison of methods using the minimum MSE among evaluation days. The last column represents the mean across all datasets.}
\label{tab:min_mse}
\end{table}

\begin{table}[htpb]
\hspace{-1 cm}
\resizebox{16 cm}{!}{
\begin{tabular}{lcccccccccc}
\toprule
Method & C1 & C2 & F1 & F2 & M1 & M2 & M3 & P & S1 & S2 \\
\midrule
Deep ESN Unif. & 0.99 & 0.9 & 0.99 & 0.9 & 0.9 & 0.9 & 0.9 & 0.99 & 0.9 & 0.9 \\
Deep ESN Prog. & 0.999 & 0.99 & 0.999 & 0.999 & 0.999 & 0.999 & 0.999 & 0.999 & 0.999 & 0.999 \\
Deep ESN Inv. & 0.9 & 0.3 & 0.9 & 0.7 & 0.5 & 0.7 & 0.9 & 0.001 & 0.9 & 0.5 \\
\midrule
Deep ESN Global Fix. & 1e-32, 0.1 & 1e-32, 0.1 & 1e-32, 0.1 & 1e-32, 0.3 & 1e-32, 0.3 & 1e-06, 0.1 & 1e-32, 0.1 & 1e-32, 0.1 & 1e-32, 0.1 & 1e-32, 0.1 \\
Deep ESN Global Fix. MI & 1e-06, 0.1 & 1e-32, 0.3 & 1e-32, 0.1 & 1e-32, 0.5 & 0.1, 0.1 & 1e-06, 0.3 & 1e-32, 0.1 & 1e-32, 0.3 & 1e-32, 0.1 & 1e-32, 0.1 \\
Deep ESN Layer Fix. & 1e-06, 0.1 & 1e-32, 0.1 & 1e-32, 0.1 & 1e-32, 0.3 & 1e-32, 0.3 & 1e-06, 0.1 & 1e-32, 0.1 & 1e-32, 0.1 & 1e-32, 0.1 & 1e-32, 0.1 \\
Deep ESN Layer Fix. MI & 1e-06, 0.1 & 1e-32, 0.3 & 1e-32, 0.1 & 1e-32, 0.5 & 0.1, 0.1 & 1e-06, 0.3 & 1e-32, 0.1 & 1e-32, 0.3 & 1e-32, 0.1 & 1e-32, 0.1 \\
\midrule
Deep ESN Layer Opt. Unif. & 1e-32, 0.9 & 1e-32, 0.9 & 1e-32, 0.9 & 1e-32, 0.9 & 1e-32, 0.7 & 1e-06, 0.9 & 1e-32, 0.9 & 1e-32, 0.9 & 1e-32, 0.9 & 1e-32, 0.9 \\
Deep ESN Layer Opt. Inv. & 1e-32, 0.9 & 1e-32, 0.1 & 1e-32, 0.9 & 1e-32, 0.5 & 1e-32, 0.3 & 1e-06, 0.7 & 1e-32, 0.9 & 1e-32, 0.001 & 1e-32, 0.9 & 1e-32, 0.3 \\
Deep ESN Layer Opt. Prog. & 1e-06, 0.999 & 1e-32, 0.9 & 1e-06, 0.999 & 1e-32, 0.9 & 0.1, 0.999 & 1e-06, 0.9 & 1e-06, 0.99 & 1e-06, 0.999 & 1e-06, 0.999 & 1e-32, 0.9 \\
Deep ESN Global Opt. MI & 1e-06, 0.99 & 1e-32, 0.9 & 1e-32, 0.99 & 0.1, 0.99 & 0.1, 0.99 & 1e-06, 0.9 & 1e-32, 0.9 & 1e-32, 0.9 & 1e-32, 0.99 & 1e-32, 0.9 \\
Deep ESN Layer Opt. Unif. MI & 1e-06, 0.9 & 1e-32, 0.9 & 1e-32, 0.9 & 1e-32, 0.9 & 0.1, 0.99 & 1e-06, 0.9 & 1e-32, 0.9 & 1e-32, 0.9 & 1e-32, 0.9 & 1e-32, 0.9 \\
Deep ESN Layer Opt. Inv. MI & 1e-06, 0.9, 6 & 1e-32, 0.001, 5 & 1e-32, 0.9, 9 & 1e-32, 0.5, 9 & 1e-32, 0.01, 9 & 1e-06, 0.5, 7 & 1e-32, 0.9, 5 & 1e-32, 0.001, 5 & 1e-32, 0.9, 8 & 1e-32, 0.1, 5 \\
Deep ESN Layer Opt. Prog. MI & 1e-06, 0.999 & 1e-32, 0.9 & 1e-06, 0.999 & 1e-32, 0.9 & 0.1, 0.999 & 1e-06, 0.9 & 1e-32, 0.9 & 1e-06, 0.999 & 1e-06, 0.999 & 1e-32, 0.9 \\
\midrule
Deep ESN IP & 1e-06 & 1e-06 & 1e-32 & 1e-06 & 1e-06 & 0.1 & 1e-06 & 0.1 & 1e-06 & 1e-06 \\
Deep ESN & 0.1 & 0.1 & 0.1 & 0.1 & 0.1 & 0.1 & 0.1 & 0.1 & 0.1 & 0.1 \\
\midrule
Leaky ESN & 1 & 0.8 & 1 & 1 & 0.8 & 0.8 & 1 & 0.6 & 1 & 1 \\
EuSN & 1, 1 & 1, 1 & 1, 1 & 1, 1 & 1, 1 & 1, 1 & 1, 1 & 1, 1 & 1, 1 & 1, 1 \\
R-ESN & 1 & 0.8 & 1 & 1 & 1 & 1 & 1 & 0.6 & 1 & 1 \\
Deep ESN PCA & 0.99 & 0.99 & 0.99 & 0.99 & 0.99 & 0.99 & 0.99 & 0.99 & 0.99 & 0.99 \\
DRPedESN $L_1$ & 0.7 & 0.5 & 0.95 & 0.7 & 0.5 & 0.95 & 0.5 & 0.55 & 0.5 & 0.65 \\
DRPedESN $L_2$ & 0.75 & 0.8 & 0.9 & 0.95 & 0.95 & 0.75 & 0.7 & 0.85 & 0.8 & 0.6 \\
DRPedESN $L_3$ & 0.65 & 0.9 & 0.7 & 0.85 & 0.6 & 0.95 & 0.95 & 0.8 & 0.8 & 0.8 \\
DRPedESN $L_4$ & 0.9 & 0.9 & 0.95 & 0.9 & 0.55 & 0.6 & 0.7 & 0.85 & 0.85 & 0.75 \\
DRPedESN $L_5$ & 0.95 & 0.85 & 0.85 & 0.55 & 0.7 & 0.95 & 0.9 & 0.8 & 0.9 & 0.75 \\
DRPedESN Agg. & InvS & InvS & InvS & InvS & Softmax & Softmax & Softmax & Softmax & Inv & InvS \\
\bottomrule
\end{tabular} }
\caption{Best hyperparameters validated for each method and dataset. Methods are grouped by blocks. Hyperparameter $p$ or $\tau$ were tuned for the first and third blocks (last value); $\lambda_{ridge}$ was tuned for the second, third, and fourth blocks (first value); the redundancy sensitivity $\lambda$ was tuned for the second block (last value). We also tuned the number of layers $L$ for Deep ESN Layer Opt. Inv. MI (last value). For Deep ESN PCA, the explained variance was tuned. For DRPedESN, $L_i$ represents the pruning ratio tuned for each layer. The leaky integrator $\alpha$ was tuned for Leaky ESN, R-ESN, and EuSN. For EuSN, $\gamma$ was also tuned (last value). }
\label{tab:details_industrial_models}
\end{table}

\end{document}